\documentclass[11pt]{article}

\usepackage[letterpaper,margin=1in]{geometry}
\usepackage[T1]{fontenc}
\usepackage{amsmath}
\usepackage{newtxtext,newtxmath}
\usepackage{microtype}
\usepackage{graphicx}
\usepackage{booktabs}
\usepackage{xcolor}
\usepackage{enumitem}
\usepackage{placeins}
\usepackage{array}
\usepackage{colortbl}
\usepackage[round,authoryear]{natbib}
\usepackage[font=small,labelfont=bf]{caption}
\usepackage[colorlinks=true,linkcolor=blue!60!black,citecolor=blue!60!black,urlcolor=blue!60!black]{hyperref}
\usepackage{xurl}
\usepackage[capitalise,noabbrev]{cleveref}

\definecolor{oursrow}{RGB}{222,235,250}
\makeatletter
\newcommand{\floatconts}[3]{%
  \def\@tmpfig{figure}%
  \ifx\@captype\@tmpfig
    {\centering #3\par}\vskip0.5\baselineskip #2\label{#1}%
  \else
    #2\label{#1}\vskip0.5\baselineskip {\centering #3\par}%
  \fi}
\makeatother
\newcommand{\tableref}[1]{\Cref{#1}}
\newcommand{\figureref}[1]{\Cref{#1}}
\newcommand{\sectionref}[1]{\Cref{#1}}
\newcommand{\appendixref}[1]{\Cref{#1}}
\newcommand{\equationref}[1]{\Cref{#1}}
\crefname{equation}{Equation}{Equations}
\newenvironment{keywords}{\par\medskip\noindent\textbf{Keywords:}\ }{\par}
\newcommand{\midlacknowledgments}[1]{\section*{Acknowledgments}#1}

\providecommand{\best}[1]{\textbf{#1}}
\providecommand{\tie}[1]{\underline{#1}}
\providecommand{\refwin}[1]{#1$^{\star}$}
\newcommand{\AucAIdiagnosisADNICNvsMCI}{0.770}
\newcommand{\AucAIdiagnosisADNICNvsMCISD}{0.050}
\newcommand{\AucNeuroJEPAADNICNvsMCI}{0.802}
\newcommand{\AucNeuroJEPAADNICNvsMCISD}{0.047}
\newcommand{\AucNeuroVFMADNICNvsMCI}{0.728}
\newcommand{\AucNeuroVFMADNICNvsMCISD}{0.054}
\newcommand{\AucAGJEPAADNICNvsMCI}{0.804}
\newcommand{\AucAGJEPAADNICNvsMCISD}{0.046}
\newcommand{\AucLURIAADNICNvsMCI}{0.847}
\newcommand{\AucLURIAADNICNvsMCISD}{0.042}
\newcommand{\AucAIdiagnosisADNICNvsAD}{0.853}
\newcommand{\AucAIdiagnosisADNICNvsADSD}{0.045}
\newcommand{\AucNeuroJEPAADNICNvsAD}{0.903}
\newcommand{\AucNeuroJEPAADNICNvsADSD}{0.038}
\newcommand{\AucNeuroVFMADNICNvsAD}{0.848}
\newcommand{\AucNeuroVFMADNICNvsADSD}{0.047}
\newcommand{\AucAGJEPAADNICNvsAD}{0.889}
\newcommand{\AucAGJEPAADNICNvsADSD}{0.047}
\newcommand{\AucLURIAADNICNvsAD}{0.906}
\newcommand{\AucLURIAADNICNvsADSD}{0.039}
\newcommand{\AucAIdiagnosisADNIMCIvsAD}{0.734}
\newcommand{\AucAIdiagnosisADNIMCIvsADSD}{0.056}
\newcommand{\AucNeuroJEPAADNIMCIvsAD}{0.635}
\newcommand{\AucNeuroJEPAADNIMCIvsADSD}{0.062}
\newcommand{\AucNeuroVFMADNIMCIvsAD}{0.661}
\newcommand{\AucNeuroVFMADNIMCIvsADSD}{0.059}
\newcommand{\AucAGJEPAADNIMCIvsAD}{0.676}
\newcommand{\AucAGJEPAADNIMCIvsADSD}{0.060}
\newcommand{\AucLURIAADNIMCIvsAD}{0.755}
\newcommand{\AucLURIAADNIMCIvsADSD}{0.054}
\newcommand{\AucAIdiagnosisAIBLCNvsMCI}{0.589}
\newcommand{\AucAIdiagnosisAIBLCNvsMCISD}{0.034}
\newcommand{\AucNeuroJEPAAIBLCNvsMCI}{0.694}
\newcommand{\AucNeuroJEPAAIBLCNvsMCISD}{0.035}
\newcommand{\AucNeuroVFMAIBLCNvsMCI}{0.696}
\newcommand{\AucNeuroVFMAIBLCNvsMCISD}{0.034}
\newcommand{\AucAGJEPAAIBLCNvsMCI}{0.694}
\newcommand{\AucAGJEPAAIBLCNvsMCISD}{0.035}
\newcommand{\AucLURIAAIBLCNvsMCI}{0.738}
\newcommand{\AucLURIAAIBLCNvsMCISD}{0.034}
\newcommand{\AucAIdiagnosisAIBLCNvsAD}{0.830}
\newcommand{\AucAIdiagnosisAIBLCNvsADSD}{0.024}
\newcommand{\AucNeuroJEPAAIBLCNvsAD}{0.913}
\newcommand{\AucNeuroJEPAAIBLCNvsADSD}{0.017}
\newcommand{\AucNeuroVFMAIBLCNvsAD}{0.827}
\newcommand{\AucNeuroVFMAIBLCNvsADSD}{0.024}
\newcommand{\AucAGJEPAAIBLCNvsAD}{0.909}
\newcommand{\AucAGJEPAAIBLCNvsADSD}{0.019}
\newcommand{\AucLURIAAIBLCNvsAD}{0.922}
\newcommand{\AucLURIAAIBLCNvsADSD}{0.018}
\newcommand{\AucAIdiagnosisAIBLMCIvsAD}{0.679}
\newcommand{\AucAIdiagnosisAIBLMCIvsADSD}{0.042}
\newcommand{\AucNeuroJEPAAIBLMCIvsAD}{0.599}
\newcommand{\AucNeuroJEPAAIBLMCIvsADSD}{0.046}
\newcommand{\AucNeuroVFMAIBLMCIvsAD}{0.626}
\newcommand{\AucNeuroVFMAIBLMCIvsADSD}{0.044}
\newcommand{\AucAGJEPAAIBLMCIvsAD}{0.718}
\newcommand{\AucAGJEPAAIBLMCIvsADSD}{0.042}
\newcommand{\AucLURIAAIBLMCIvsAD}{0.753}
\newcommand{\AucLURIAAIBLMCIvsADSD}{0.039}
\newcommand{\GlobAIdiagnosisADNIMMSEMAE}{2.136}
\newcommand{\GlobAIdiagnosisADNIMMSEMAESD}{0.095}
\newcommand{\GlobAIdiagnosisADNIMMSERsq}{0.361}
\newcommand{\GlobNeuroJEPAADNIMMSEMAE}{2.190}
\newcommand{\GlobNeuroJEPAADNIMMSEMAESD}{0.172}
\newcommand{\GlobNeuroJEPAADNIMMSERsq}{0.304}
\newcommand{\GlobNeuroVFMADNIMMSEMAE}{2.463}
\newcommand{\GlobNeuroVFMADNIMMSEMAESD}{0.204}
\newcommand{\GlobNeuroVFMADNIMMSERsq}{0.175}
\newcommand{\GlobAGJEPAADNIMMSEMAE}{2.389}
\newcommand{\GlobAGJEPAADNIMMSEMAESD}{0.178}
\newcommand{\GlobAGJEPAADNIMMSERsq}{0.257}
\newcommand{\GlobLURIAADNIMMSEMAE}{2.138}
\newcommand{\GlobLURIAADNIMMSEMAESD}{0.179}
\newcommand{\GlobLURIAADNIMMSERsq}{0.357}
\newcommand{\GlobAIdiagnosisADNICDRglobalMAE}{0.238}
\newcommand{\GlobAIdiagnosisADNICDRglobalMAESD}{0.015}
\newcommand{\GlobAIdiagnosisADNICDRglobalRsq}{0.411}
\newcommand{\GlobNeuroJEPAADNICDRglobalMAE}{0.228}
\newcommand{\GlobNeuroJEPAADNICDRglobalMAESD}{0.014}
\newcommand{\GlobNeuroJEPAADNICDRglobalRsq}{0.373}
\newcommand{\GlobNeuroVFMADNICDRglobalMAE}{0.256}
\newcommand{\GlobNeuroVFMADNICDRglobalMAESD}{0.016}
\newcommand{\GlobNeuroVFMADNICDRglobalRsq}{0.224}
\newcommand{\GlobAGJEPAADNICDRglobalMAE}{0.242}
\newcommand{\GlobAGJEPAADNICDRglobalMAESD}{0.014}
\newcommand{\GlobAGJEPAADNICDRglobalRsq}{0.307}
\newcommand{\GlobLURIAADNICDRglobalMAE}{0.221}
\newcommand{\GlobLURIAADNICDRglobalMAESD}{0.013}
\newcommand{\GlobLURIAADNICDRglobalRsq}{0.415}
\newcommand{\GlobAIdiagnosisAIBLMMSEMAE}{3.254}
\newcommand{\GlobAIdiagnosisAIBLMMSEMAESD}{0.106}
\newcommand{\GlobAIdiagnosisAIBLMMSERsq}{0.102}
\newcommand{\GlobNeuroJEPAAIBLMMSEMAE}{2.145}
\newcommand{\GlobNeuroJEPAAIBLMMSEMAESD}{0.096}
\newcommand{\GlobNeuroJEPAAIBLMMSERsq}{0.380}
\newcommand{\GlobNeuroVFMAIBLMMSEMAE}{2.513}
\newcommand{\GlobNeuroVFMAIBLMMSEMAESD}{0.112}
\newcommand{\GlobNeuroVFMAIBLMMSERsq}{0.124}
\newcommand{\GlobAGJEPAAIBLMMSEMAE}{2.194}
\newcommand{\GlobAGJEPAAIBLMMSEMAESD}{0.096}
\newcommand{\GlobAGJEPAAIBLMMSERsq}{0.365}
\newcommand{\GlobLURIAAIBLMMSEMAE}{1.857}
\newcommand{\GlobLURIAAIBLMMSEMAESD}{0.100}
\newcommand{\GlobLURIAAIBLMMSERsq}{0.424}
\newcommand{\GlobAIdiagnosisAIBLCDRglobalMAE}{0.362}
\newcommand{\GlobAIdiagnosisAIBLCDRglobalMAESD}{0.011}
\newcommand{\GlobAIdiagnosisAIBLCDRglobalRsq}{0.087}
\newcommand{\GlobNeuroJEPAAIBLCDRglobalMAE}{0.307}
\newcommand{\GlobNeuroJEPAAIBLCDRglobalMAESD}{0.009}
\newcommand{\GlobNeuroJEPAAIBLCDRglobalRsq}{0.224}
\newcommand{\GlobNeuroVFMAIBLCDRglobalMAE}{0.269}
\newcommand{\GlobNeuroVFMAIBLCDRglobalMAESD}{0.011}
\newcommand{\GlobNeuroVFMAIBLCDRglobalRsq}{0.201}
\newcommand{\GlobAGJEPAAIBLCDRglobalMAE}{0.291}
\newcommand{\GlobAGJEPAAIBLCDRglobalMAESD}{0.010}
\newcommand{\GlobAGJEPAAIBLCDRglobalRsq}{0.260}
\newcommand{\GlobLURIAAIBLCDRglobalMAE}{0.250}
\newcommand{\GlobLURIAAIBLCDRglobalMAESD}{0.009}
\newcommand{\GlobLURIAAIBLCDRglobalRsq}{0.375}
\newcommand{\DomAIdiagnosisMemoryMAE}{0.468}
\newcommand{\DomAIdiagnosisMemoryMAESD}{0.027}
\newcommand{\DomNeuroJEPAMemoryMAE}{0.463}
\newcommand{\DomNeuroJEPAMemoryMAESD}{0.040}
\newcommand{\DomNeuroVFMMemoryMAE}{0.504}
\newcommand{\DomNeuroVFMMemoryMAESD}{0.043}
\newcommand{\DomAGJEPAMemoryMAE}{0.475}
\newcommand{\DomAGJEPAMemoryMAESD}{0.039}
\newcommand{\DomLURIAMemoryMAE}{0.440}
\newcommand{\DomLURIAMemoryMAESD}{0.036}
\newcommand{\DomAIdiagnosisOrientationMAE}{0.434}
\newcommand{\DomAIdiagnosisOrientationMAESD}{0.030}
\newcommand{\DomNeuroJEPAOrientationMAE}{0.465}
\newcommand{\DomNeuroJEPAOrientationMAESD}{0.040}
\newcommand{\DomNeuroVFMOrientationMAE}{0.509}
\newcommand{\DomNeuroVFMOrientationMAESD}{0.044}
\newcommand{\DomAGJEPAOrientationMAE}{0.495}
\newcommand{\DomAGJEPAOrientationMAESD}{0.041}
\newcommand{\DomLURIAOrientationMAE}{0.429}
\newcommand{\DomLURIAOrientationMAESD}{0.041}
\newcommand{\DomAIdiagnosisExecutiveattentionMAE}{0.381}
\newcommand{\DomAIdiagnosisExecutiveattentionMAESD}{0.022}
\newcommand{\DomNeuroJEPAExecutiveattentionMAE}{0.448}
\newcommand{\DomNeuroJEPAExecutiveattentionMAESD}{0.044}
\newcommand{\DomNeuroVFMExecutiveattentionMAE}{0.498}
\newcommand{\DomNeuroVFMExecutiveattentionMAESD}{0.045}
\newcommand{\DomAGJEPAExecutiveattentionMAE}{0.505}
\newcommand{\DomAGJEPAExecutiveattentionMAESD}{0.040}
\newcommand{\DomLURIAExecutiveattentionMAE}{0.488}
\newcommand{\DomLURIAExecutiveattentionMAESD}{0.040}
\newcommand{\DomAIdiagnosisLanguageMAE}{0.373}
\newcommand{\DomAIdiagnosisLanguageMAESD}{0.039}
\newcommand{\DomNeuroJEPALanguageMAE}{0.430}
\newcommand{\DomNeuroJEPALanguageMAESD}{0.047}
\newcommand{\DomNeuroVFMLanguageMAE}{0.474}
\newcommand{\DomNeuroVFMLanguageMAESD}{0.052}
\newcommand{\DomAGJEPALanguageMAE}{0.423}
\newcommand{\DomAGJEPALanguageMAESD}{0.047}
\newcommand{\DomLURIALanguageMAE}{0.392}
\newcommand{\DomLURIALanguageMAESD}{0.048}
\newcommand{\DomAIdiagnosisVisuospatialMAE}{0.567}
\newcommand{\DomAIdiagnosisVisuospatialMAESD}{0.036}
\newcommand{\DomNeuroJEPAVisuospatialMAE}{0.598}
\newcommand{\DomNeuroJEPAVisuospatialMAESD}{0.046}
\newcommand{\DomNeuroVFMVisuospatialMAE}{0.537}
\newcommand{\DomNeuroVFMVisuospatialMAESD}{0.048}
\newcommand{\DomAGJEPAVisuospatialMAE}{0.525}
\newcommand{\DomAGJEPAVisuospatialMAESD}{0.048}
\newcommand{\DomLURIAVisuospatialMAE}{0.524}
\newcommand{\DomLURIAVisuospatialMAESD}{0.050}
\newcommand{\PvAIdiagnosisCNvsMCIHolm}{0.004}
\newcommand{\PvAIdiagnosisCNvsADHolm}{0.005}
\newcommand{\PvAIdiagnosisMCIvsADHolm}{0.029}
\newcommand{\PvNeuroJEPACNvsMCIHolm}{0.027}
\newcommand{\PvNeuroJEPACNvsADHolm}{0.034}
\newcommand{\PvNeuroJEPAMCIvsADHolm}{0.002}
\newcommand{\PvNeuroVFMCNvsMCIHolm}{0.017}
\newcommand{\PvNeuroVFMCNvsADHolm}{{<}0.001}
\newcommand{\PvNeuroVFMMCIvsADHolm}{0.013}
\newcommand{\PvAGJEPACNvsMCIHolm}{0.021}
\newcommand{\PvAGJEPACNvsADHolm}{0.029}
\newcommand{\PvAGJEPAMCIvsADHolm}{0.046}
\newcommand{\pvNumSignificant}{12}

\newcommand{\NADNICNvsMCINeg}{38}
\newcommand{\NADNICNvsMCIPos}{65}
\newcommand{\NADNICNvsADNeg}{38}
\newcommand{\NADNICNvsADPos}{32}
\newcommand{\NADNIMCIvsADNeg}{65}
\newcommand{\NADNIMCIvsADPos}{32}
\newcommand{\NAIBLCNvsMCINeg}{362}
\newcommand{\NAIBLCNvsMCIPos}{78}
\newcommand{\NAIBLCNvsADNeg}{362}
\newcommand{\NAIBLCNvsADPos}{87}
\newcommand{\NAIBLMCIvsADNeg}{78}
\newcommand{\NAIBLMCIvsADPos}{87}
\newcommand{\PvNCNvsMCI}{543}
\newcommand{\PvNCNvsAD}{519}
\newcommand{\PvNMCIvsAD}{262}

\defcitealias{singh2024coboom}{Singh et al., 2024}

\title{\textbf{LURIA: Cognition-Aware Anatomy-Guided JEPA for Neurodegenerative Representation Learning}}
\author{%
  \normalsize\begin{tabular}{c}
  Ayantika Das$^{\dagger}$ \quad Azad Singh$^{\dagger}$ \quad Ankit Kumar \quad Amog Rao \quad Anirban Porya\\
  Aiman Farooq \quad Sowbhagya Suresh \quad Srinivasan Iyengar \quad Mohit Jain \quad Mercy Prasanna Ranjit\\[2pt]
  {\itshape for the Alzheimer's Disease Neuroimaging Initiative}$^{*}$\\
  {\itshape and the Australian Imaging Biomarkers and Lifestyle flagship study of ageing}$^{**}$\\[6pt]
  Microsoft Research India\\[2pt]
  {\small\texttt{\{t-aydas, t-singhazad, t-ankkumar, t-raoamog, t-aniporya, t-afarooq,}}\\
  {\small\texttt{v-sosuresh, sriyengar, mohja, meranjit\}@microsoft.com}}
  \end{tabular}}
\date{}

\newcommand{\Lpp}{\mathcal{L}_{\mathrm{pp}}}
\newcommand{\Lap}{\mathcal{L}_{\mathrm{ap}}}
\newcommand{\Lpaa}{\mathcal{L}_{\mathrm{pa}\text{\_}a}}
\newcommand{\Lpad}{\mathcal{L}_{\mathrm{pa}\text{\_}d}}
\newcommand{\Lar}{\mathcal{L}_{\mathrm{ar}}}
\newcommand{\Lattna}{\mathcal{L}_{\mathrm{attn}\text{\_}a}}
\newcommand{\Lattnd}{\mathcal{L}_{\mathrm{attn}\text{\_}d}}
\newcommand{\Lov}{\mathcal{L}_{\mathrm{ov}}}
\newcommand{\Lscore}{\mathcal{L}_{\mathrm{score}}}

\begin{document}

\maketitle
{\renewcommand{\thefootnote}{\fnsymbol{footnote}}\footnotetext[1]{Data used in preparation of this article were obtained from the Alzheimer's Disease Neuroimaging Initiative (ADNI) database (\url{adni.loni.usc.edu}). As such, the investigators within the ADNI contributed to the design and implementation of ADNI and/or provided data but did not participate in the analysis or writing of this report. A complete listing of ADNI investigators can be found at: \url{http://adni.loni.usc.edu/wp-content/uploads/how_to_apply/ADNI_Acknowledgement_List.pdf}.}\footnotetext[7]{Data used in the preparation of this article was obtained from the Australian Imaging Biomarkers and Lifestyle flagship study of ageing (AIBL) funded by the Commonwealth Scientific and Industrial Research Organisation (CSIRO) which was made available at the ADNI database (\url{www.loni.usc.edu/ADNI}). The AIBL researchers contributed data but did not participate in analysis or writing of this report. AIBL researchers are listed at \url{data.aibl.org.au/adni/}.}\footnotetext[2]{Equal contribution.}}

\begin{abstract}

Alzheimer’s disease (AD) is diagnosed through cognitive assessments of memory, orientation, executive function, language and visuospatial ability, yet structural brain changes begin years before these tests detect decline. MRI models can capture this early atrophy, but they typically learn general structural representations without identifying which changes matter for cognition. 
Cognitive domains depend on distinct brain regions, such as the medial temporal lobe for memory and the frontal cortex for executive function, so regional atrophy reflects domain-specific decline. We present LURIA, a joint-embedding predictive architecture (JEPA) that learns anatomical and cognitive representations from structural MRI. 
Alongside anatomical tokens for early-affected regions, LURIA adds one cognitive token per domain. These tokens learn from cognitive assessments during pretraining, yet LURIA requires only MRI at inference. 
Trained on ADNI and evaluated without refitting on held-out ADNI and external AIBL subjects, LURIA improves AUROC by 4.3 and 4.2 points for cognitively normal (CN) versus mild cognitive impairment (MCI) and by 7.9 and 3.5 points for MCI versus AD over the strongest MRI baseline. Token analysis reveals a clear division of roles: anatomical tokens contribute most to distinguishing CN from MCI, whereas cognitive tokens contribute most to distinguishing MCI from AD. By linking brain structure to cognition, LURIA moves MRI-based AD assessment toward earlier detection and more accurate staging.

\end{abstract}


\section{Introduction}

Alzheimer's disease (AD) progresses from cognitively normal (CN) ageing through mild cognitive impairment (MCI) to dementia \citep{Jack_2018,Albert_2011,McKhann_2011}, with brain anatomy changing throughout.
Early atrophy affects the entorhinal cortex, hippocampus and amygdala, with enlargement of the adjacent temporal horn and lateral ventricles \citep{Braak_1991,jack2013tracking}.
As the disease advances, atrophy spreads into neocortical regions that support specific abilities, such as the temporal cortex for language, the parietal cortex for visuospatial function and the frontal cortex for executive function, in parallel with decline in the corresponding cognitive domains \citep{seeley2009networks,ossenkoppele2016tau}.
Cognitive assessments, from global scales such as the Mini-Mental State Examination (MMSE) \citep{Folstein_1975} and the Clinical Dementia Rating (CDR) \citep{Morris_1993} to domain-level tests, remain the clinical gold standard for staging \citep{Albert_2011,McKhann_2011}.
However, full assessment needs time and expertise that primary care often lacks \citep{alzola2024neuropsychological}, and detects decline only once it becomes evident, whereas atrophy appears well before symptom onset \citep{bateman2012clinical,jack2013tracking}.
Structural MRI can capture these changes before cognitive tests do, and they carry clinical information: atrophy can point to AD and its progression \citep{Albert_2011,jack2013tracking}, and the location and amount of tissue loss reflect which abilities decline and how severely \citep{ossenkoppele2016tau,dickerson2009cortical}.
An MRI representation for AD should therefore capture both the affected brain regions and the abilities they support.

Existing brain MRI representations do not yet learn this explicitly.
Recently proposed foundation models, such as Neuro-JEPA \citep{huang2026neurojepa} and NeuroVFM \citep{kondepudi2026neurovfm}, learn general-purpose patch-level representations by predicting masked patches in latent space with a joint-embedding predictive architecture (JEPA).
They perform well across many downstream tasks, including AD classification, but their pretraining does not target the affected regions or the abilities they support.
More recently, AG-JEPA \citep{singh2026ag} adds tokens for the structures affected earliest in AD, making anatomy explicit in the representation.
Anatomy without cognition, however, is not sufficient to stratify disease stages such as MCI and AD dementia: separating them requires the extent of cognitive decline alongside atrophy \citep{Albert_2011,McKhann_2011}.
Supervised multimodal models therefore add cognitive assessments as inputs: \citet{qiu2022alzheimer} and \citet{xue2024ai} combine MRI with demographics, medical history and cognitive assessment test scores and achieve high diagnostic accuracy.
However, these models require cognitive assessment scores for each subject at inference, which may not be available in every clinical setting, and their accuracy depends on which tests a patient has completed.

This motivates us to propose LURIA, named after Alexander Luria, who related each cognitive function to specific brain regions.
LURIA uses cognitive assessments during pretraining rather than at inference.
Cognitive assessments reflect anatomy: each cognitive domain depends on specific brain regions \citep{bates2003voxel,dickerson2009cortical}, so a patient's test scores in a domain, paired with their MRI, show which regional changes underlie decline in that domain.
LURIA builds on AG-JEPA, keeping its anatomy tokens for the early-affected medial temporal and ventricular structures and adding one cognitive token per domain.
During pretraining, cognitive assessments supervise these tokens: each token predicts a score for its domain, and its attention is guided towards the regions that support that domain, extending the representation beyond a predefined set of structures.

\noindent\textbf{Key contributions.}
\begin{enumerate}[leftmargin=*,topsep=0pt,itemsep=1pt,parsep=0pt]
 \item \textbf{Cognitive tokens.} We introduce \textbf{LURIA}, to our knowledge the first brain MRI representation model to learn a dedicated token for each cognitive domain (memory, orientation, executive function, language and visuospatial ability) during pretraining. Each token is a compact, self-contained readout of its domain, and together they form a cognitive profile that can be derived from MRI alone without cognitive testing at inference. 
\item \textbf{Cognition grounded in brain regions.} During pretraining, each cognitive token is guided by cognitive test scores towards the brain regions that support its domain and summarizes them. LURIA thus estimates each domain from its supporting regions within a single MRI representation, with no cognitive scores needed at inference.
\item \textbf{Joint anatomy--cognition representation.} Anatomy tokens capture disease-related structural change, and cognitive tokens its functional consequences, learned together in a shared latent space. LURIA thereby couples structural variation with domain-level cognitive variation, and ablations confirm that the two are complementary.
\item \textbf{Interpretability by design.} Anatomy tokens anchor disease to specific structures, and cognitive tokens anchor each domain to the regions that support it. Their roles mirror the course of AD: anatomy tokens are most informative for CN/MCI discrimination, and cognitive tokens for MCI/AD discrimination.
\item \textbf{State-of-the-art, generalisable Alzheimer's disease staging.} LURIA achieves the highest AUROC on every diagnostic task in both cohorts, with all paired comparisons significant, surpassing even a multimodal model that uses cognitive scores at inference. On the external AIBL cohort, it leads patch-based foundation models by 4.2 AUROC points for CN/MCI and 12.7 points for MCI/AD (widening from 9.4 points on ADNI), and the strongest MRI baseline overall by 4.2 and 3.5 points, evidence of robust out-of-distribution generalisation.
\end{enumerate}

\noindent\label{sec:related}\textbf{Related work}: Self-supervised methods learn representations without labels, by matching augmented views \citetext{\citealp{grill2020bootstraplatentnewapproach,oquab2024dinov2}; \citetalias{singh2024coboom}}, reconstructing masked content \citep{he2022mae} or, as in JEPAs, predicting masked regions in latent space \citep{assran2023ijepa}.
Brain MRI foundation models such as Neuro-JEPA, NeuroVFM, BrainIAC and BrainDINO apply these objectives at scale \citep{huang2026neurojepa,kondepudi2026neurovfm,tak2026brainiac,wu2026braindino}, without clinical information such as cognitive assessments; cognition enters only in downstream evaluation.
AG-JEPA \citep{singh2026ag} brings anatomy into pretraining, with one token for each structure affected earliest in AD, but not cognition.
Studies that model diagnosis or cognition from MRI are task-specific: they predict diagnosis or cognitive scores from the scan \citep{wen2020cnnad,stonnington2010predicting,zhang2012multimodal}, take test scores as inputs \citep{qiu2022alzheimer,xue2024ai} or use them as a teacher signal \citep{guan2021mri}, so each is trained for one task or needs tests at inference.
ADNI domain composites summarise the test battery by cognitive domain \citep{crane2012memory,gibbons2012executive,choi2020language}.
LURIA instead builds cognition into the pretrained representation through \emph{cognitive tokens}, one per domain, each supervised by its domain composite and guided towards the regions that support it; \appendixref{app:related} gives a detailed review.

\section{Method}
\label{sec:method}

LURIA represents a brain MRI from ADNI\footnote{Data used in the preparation of this article were obtained from the Alzheimer's Disease Neuroimaging Initiative (ADNI) database (\url{adni.loni.usc.edu}). The ADNI was launched in 2003 as a public-private partnership, led by Principal Investigator Michael W. Weiner, MD. The original goal of ADNI was to test whether serial magnetic resonance imaging (MRI), positron emission tomography (PET), other biological markers, and clinical and neuropsychological assessment can be combined to measure the progression of mild cognitive impairment (MCI) and early Alzheimer's disease (AD). The current goals include validating biomarkers for clinical trials, improving the generalizability of ADNI data by increasing diversity in the participant cohort, and to provide data concerning the diagnosis and progression of Alzheimer's disease to the scientific community. For up-to-date information, see \url{adni.loni.usc.edu}.} with three kinds of embedding, shown in \figureref{fig:architecture}: patch tokens for spatial locations, anatomy tokens for brain structures affected in dementia, and cognitive tokens for cognitive domains; it is evaluated on ADNI and AIBL\footnote{Data was collected by the AIBL study group. AIBL study methodology has been reported previously \citep{Ellis_2009}.}.
Training groups these streams through latent prediction (\sectionref{sec:backbone}), ties each anatomy token to its region (\sectionref{sec:anatomy}) and grounds each cognitive token in its domain (\sectionref{sec:domains}).

\begin{figure}[tbp]
\floatconts
  {fig:architecture}
  {\caption{\textbf{Overview of LURIA.} (A)~JEPA backbone with cognitive ($d$) and anatomy ($a$) tokens, (B)~anatomical grounding, (C)~cognitive domain grounding and (D)~attention guidance. Inference uses only the context encoder.}}
  {\includegraphics[width=0.8\linewidth]{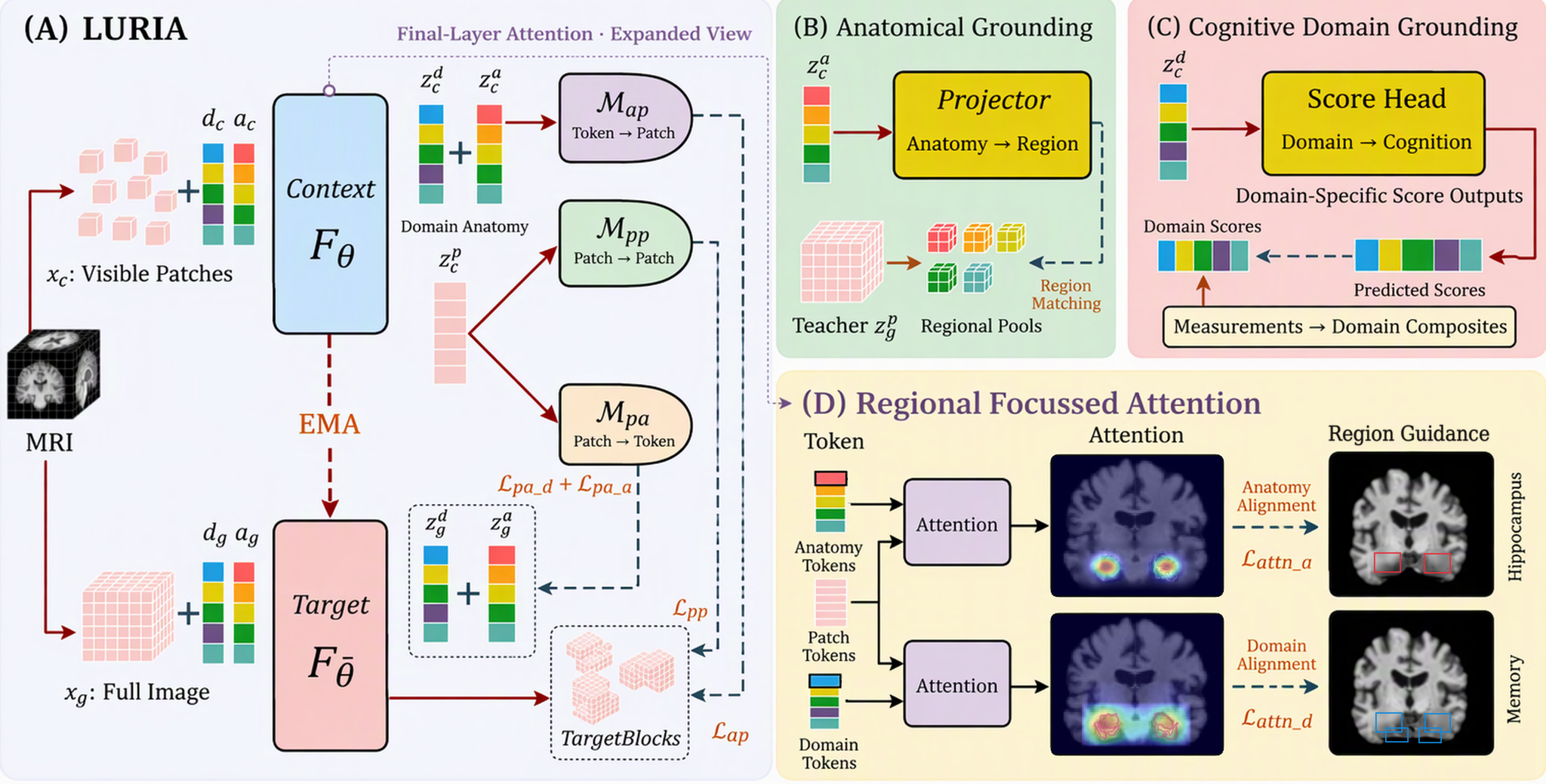}}
\end{figure}

\subsection{Anatomy-guided JEPA backbone}
\label{sec:backbone}

\noindent\textbf{Latent prediction.}
LURIA comprises of a context encoder $F_\theta$, a target encoder $F_{\bar\theta}$, and learnable anatomy and cognitive tokens. The context encoder has a 3D Vision Transformer backbone with mixture-of-experts (MoE) blocks, which are randomly initialised; the target encoder starts as a copy of the context encoder.
Given a volume $x_g$, a set of target patches is masked and $x_c$ denotes the visible context.
All targets are layer-normalised and carry a stop-gradient, and all losses use the smooth-$L_1$ distance $\ell$.

\noindent\textbf{Anatomy and cognitive tokens.}
LURIA prepends two sets of learnable tokens to the patch sequence: $K=5$ cognitive tokens $d$, one each for memory, orientation, executive function/attention, language and visuospatial function, and $R=5$ anatomy tokens $a$ for the hippocampus, entorhinal cortex, amygdala, temporal horn and lateral ventricle.
Each set has a copy in the context and target branches, marked by the subscripts $c$ and $g$ as for the inputs. The tokens are processed jointly with the patches through all encoder blocks, giving $(z^d_c,z^a_c,z^p_c)=F_\theta(x_c,d_c,a_c)$ and $(z^d_g,z^a_g,z_g)=F_{\bar\theta}(x_g,d_g,a_g)$, with target patch embeddings $z^p_g$ taken from $z_g$ at the masked positions $p_g$.

\noindent\textbf{Predictive objectives.}
Three lightweight transformer predictors couple the patch and token streams.
The patch predictor recovers the masked patches from the visible ones, $\Lpp=\ell\big(\mathcal{M}_{\mathrm{pp}}(z^p_c,p_g),z^p_g\big)$, which keeps the representation faithful to the volume at full spatial resolution.
The token-to-patch predictor recovers the same patches from the anatomy and cognitive tokens alone, $\Lap=\ell\big(\mathcal{M}_{\mathrm{ap}}(z^d_c,z^a_c,p_g),z^p_g\big)$; since it has no access to the patch embeddings, the tokens must summarise the scan.
The patch-to-token predictor maps the visible patch embeddings to the tokens of the target encoder, $\Lpad=\ell\big(\mathcal{M}_{\mathrm{pa}}(z^p_c)_d,z^d_g\big)$ and $\Lpaa=\ell\big(\mathcal{M}_{\mathrm{pa}}(z^p_c)_a,z^a_g\big)$; since these targets are computed from the complete volume, they must be inferred from partial evidence.
Together, the three objectives make the patch and token streams describe the scan consistently, at the level of patches and of whole structures and domains.

\subsection{Anatomical grounding}
\label{sec:anatomy}

\noindent\textbf{Coverage and regional targets.}
The five anatomy regions cover medial temporal atrophy and the enlargement of the adjacent ventricles \citep{Braak_1991,jack2013tracking}.
We segment them with the pretrained FastSurfer tool \citep{henschel2020fastsurfer}, which follows the FreeSurfer and Desikan--Killiany label conventions \citep{fischl2002whole,desikan2006automated}.
For each region, we average its mask within every patch and normalise the result to sum to one.
This gives a coverage matrix $C\in\mathbb{R}^{R\times N}$, whose row $C_r$ shows how region $r$ is spread over the $N$ patches (\appendixref{app:coverage-def}).
We use $C$ to give each anatomy token a target that summarises its region: the coverage-weighted average of the target-encoder patch embeddings, $z^{\mathrm{reg}}_{g,r}=\mathrm{LN}\big(\sum_n C_{r,n}\,\mathrm{LN}(z_{g,n})\big)$.
The alignment loss $\Lar$ matches each context anatomy token, through a shared projector, to its regional target:
\begin{equation}
\label{eq:align}
\Lar=\operatorname*{mean}_{r}\,\ell\big(\mathcal{M}_{\mathrm{ar}}(z^a_{c,r}),\,z^{\mathrm{reg}}_{g,r}\big).
\end{equation}

\noindent\textbf{Anatomical attention.}
$\Lar$ fixes \emph{what} an anatomy token encodes, but not \emph{where} it looks.
LURIA therefore adds an attention loss that keeps each anatomy token's attention on its own region.
We take the attention of token $r$ in the final encoder layer, average it over heads and normalise it over the context patches to obtain $\phi_r$.
Its target $t_r$ is the coverage $C_r$ on these context patches, also normalised to sum to one.
The attention loss has two terms.
A cross-entropy term, $\Lattna=-\operatorname{mean}_{r}\langle t_r,\log\phi_r\rangle$, pulls the attention of each token onto its region.
An overlap term, $\Lov=\operatorname{mean}_{r\neq s}\langle\phi_r,\phi_s\rangle$, discourages tokens of neighbouring structures, such as the hippocampus and amygdala, from attending to the same patches (worked examples in \appendixref{app:attention-example}).
To keep the anatomy regions visible to the context encoder, we redraw each mask so that about a quarter of the anatomy patches stay in the context; \appendixref{app:context} describes this region-aware context sampling in detail.

\subsection{Cognitive Domain Grounding}
\label{sec:domains}

Latent prediction and anatomical grounding capture brain structure, but carry no information about cognitive function.
Cognitive domain grounding brings neuropsychological assessments into JEPA pretraining as privileged information \citep{vapnik2009lupi}: available during training, never required at inference.
Each cognitive token receives two signals: \emph{what} to encode, from a domain score, and \emph{where} to look, from guidance towards the domain's regions.

\noindent\textbf{Domain composites.}
We map 38 ADNI items from the MMSE, CDR, ADAS-Cog, Logical Memory, RAVLT, Trail Making, digit span, digit symbol, clock drawing, category fluency and Boston Naming tests to $K=5$ cognitive domains, one per cognitive token; \tableref{tab:items} lists the items of each domain.
For each domain $k\in\{1,\dots,K\}$, its items are standardised and averaged into a single composite score $c_k$, oriented so that higher values mean better cognition (\appendixref{app:composites}).
As it averages the items a subject has completed, it stays defined when some tests are missing; a domain with no completed item is treated as missing.

\noindent\textbf{What to encode: score supervision.}
A linear score head, specified in \tableref{tab:hparams}, predicts $\hat c_k$ from the context cognitive token $z^d_{c,k}$ alone and is trained against $c_k$,
\begin{equation}
\label{eq:score}
\Lscore=\operatorname*{mean}_{k\in\mathcal{D}}\;\operatorname*{mean}_{b\in B_k}\,\big(\hat c_{b,k}-c_{b,k}\big)^2 ,
\end{equation}
where $B_k$ is the set of subjects $b$ in the batch with a measured composite for domain $k$, and $\mathcal{D}$ the set of domains with at least one such subject.
Averaging within domains first keeps frequently measured domains from dominating training.
A linear head per domain cannot draw on other tokens or non-linear features, so the information must lie in token $k$ itself.

\noindent\textbf{Where to look: regional guidance.}
A score alone does not constrain where a token looks.
LURIA therefore adds a guidance loss that steers each cognitive token's attention towards the brain regions that support its domain, such as the medial temporal lobe for memory or parietal and lateral occipital cortex for visuospatial function (\appendixref{app:regions}).
For each scan, we build a target map $t_k$ over the visible patches, weighting each patch by how much of these regions it contains and ignoring patches that barely touch them (\appendixref{app:domain-coverage}).
As for the anatomy tokens, we take the final-layer attention of token $k$ over the visible patches, average it over heads and normalise it to obtain $\phi_k$; the target map $t_k$ is normalised in the same way.
The guidance loss $\Lattnd=\operatorname{mean}_k\,\mathrm{KL}(t_k\,\|\,\phi_k)$ measures how far this attention lies from the target map and pulls it towards the domain's regions.
This ties each cognitive token to its domain's anatomy, so the score it encodes comes from the regions that support the domain, not the whole brain.
Because the target maps come from each scan's FastSurfer segmentation rather than test scores, guidance also covers scans without composites; \appendixref{app:validity} lists the cases in which the attention and guidance terms are skipped.

\subsection{Training objective and inference}

With $\Lar$ and $\Lscore$ from \equationref{eq:align,eq:score}, the terms are combined as $\mathcal{L}=\Lpp+\Lap+\Lpaa+\Lpad+r(e)[\lambda_{\mathrm{ar}}\Lar+\lambda_{a}\Lattna+\lambda_{d}\Lattnd]+\lambda_{\mathrm{ov}}\Lov+\lambda_{\mathrm{s}}\Lscore$, where the ramp $r(e)$ phases in the grounding terms once latent prediction is stable; \tableref{tab:training} gives the loss weights and the ramp schedule.
At inference, only the context encoder is kept, so neither segmentation nor cognitive tests are needed.

\section{Experiments}
\label{sec:experiments}

\noindent\textbf{Data.}
We use T1-weighted MRI from ADNI \citep{petersen2010adni} for training and internal evaluation, and from AIBL \citep{Ellis_2009} for external evaluation; \tableref{tab:datasets} summarises both cohorts and \appendixref{app:datasets} describes the preprocessing.
ADNI1 is split 80/20 by subject: 540 subjects (2{,}523 scans) form the training and validation set, also used to fit the probes, and 135 subjects (629 scans) form the test set.
AIBL (527 subjects, 1{,}023 scans) is used only for evaluation.
Scans are registered to the MNI atlas using ANTs and skull-stripped with HD-BET.

\noindent\textbf{Downstream tasks.}
We evaluate on ten tasks in three groups, listed with their subject counts in \tableref{tab:tasks} and motivated in \appendixref{app:tasks}.
\emph{Diagnosis:} CN vs.\ MCI, CN vs.\ AD and MCI vs.\ AD on ADNI and AIBL, measured by AUROC; CN vs.\ MCI is the early-detection task, since MCI is the earliest symptomatic stage of the AD continuum \citep{Albert_2011}.
\emph{Global cognition:} regression of MMSE (0--30) \citep{Folstein_1975} and CDR global (0--3) \citep{Morris_1993} on both cohorts.
\emph{Cognitive domains:} regression of the five ADNI domain composites (\sectionref{sec:domains}).
Regression is measured by MAE.
All results come from linear probes on frozen features, fitted on ADNI and applied unchanged to AIBL (protocol and LURIA's readout: \appendixref{app:subject-eval,app:readouts}).

\noindent\textbf{Implementation details and baselines.}
We train LURIA on ADNI for 300 epochs and evaluate its final context encoder (\appendixref{app:hparams}).
We compare with the released JEPA-based brain MRI foundation models Neuro-JEPA \citep{huang2026neurojepa} and NeuroVFM \citep{kondepudi2026neurovfm}, pretrained on 1.55M and 5.24M volumes, and with AG-JEPA, on which LURIA builds (\appendixref{app:baselines}).
We also compare with AI\_diagnosis$^\dagger$ \citep{xue2024ai}, which fuses MRI with cognitive test scores at inference.

\section{Results}
\label{sec:results}
We evaluate LURIA on three questions.
First, does cognitive grounding improve Alzheimer's staging, from detecting early cognitive impairment (CN/MCI) to separating MCI from dementia (MCI/AD), and does this gain generalise to an unseen cohort? (\sectionref{sec:results-diagnosis})
Second, can LURIA estimate a patient's global and domain-level cognitive profile from MRI, without test scores? (\sectionref{sec:results-cognition})
Third, are its anatomy and cognitive tokens interpretable, with each type carrying the signal of a different disease stage? (\sectionref{sec:results-tokens})

\subsection{Diagnosis Across the Alzheimer's Continuum}
\label{sec:results-diagnosis}

\begin{table}[tbp]
\floatconts
  {tab:diagnosis}  {\caption{\textbf{Diagnostic AUROC} with SD as subscript.
  Bold/underlined: best/second-best MRI model.
  $p$: paired DeLong test against LURIA, cohorts pooled ($^{*}p<0.05$, $^{**}p<0.01$, $^{***}p<0.001$; \appendixref{app:pvalues}).
  $^\dagger$AI\_diagnosis: MRI + recorded cognition at inference (reference, never bolded).}}  {\setlength{\tabcolsep}{0.6pt}
\begin{tabular}{lccccccccc}
\toprule
 & \multicolumn{3}{c}{CN/MCI} & \multicolumn{3}{c}{CN/AD} & \multicolumn{3}{c}{MCI/AD} \\
\cmidrule(lr){2-4}\cmidrule(lr){5-7}\cmidrule(lr){8-10}
Model & ADNI & AIBL & $p$ & ADNI & AIBL & $p$ & ADNI & AIBL & $p$ \\
\midrule
AI\_diag.$^\dagger$ & \AucAIdiagnosisADNICNvsMCI$_{\pm\AucAIdiagnosisADNICNvsMCISD}$ & \AucAIdiagnosisAIBLCNvsMCI$_{\pm\AucAIdiagnosisAIBLCNvsMCISD}$ & $^{**}$ & \AucAIdiagnosisADNICNvsAD$_{\pm\AucAIdiagnosisADNICNvsADSD}$ & \AucAIdiagnosisAIBLCNvsAD$_{\pm\AucAIdiagnosisAIBLCNvsADSD}$ & $^{**}$ & \AucAIdiagnosisADNIMCIvsAD$_{\pm\AucAIdiagnosisADNIMCIvsADSD}$ & \AucAIdiagnosisAIBLMCIvsAD$_{\pm\AucAIdiagnosisAIBLMCIvsADSD}$ & $^{*}$ \\
\midrule
NeuroJEPA & \AucNeuroJEPAADNICNvsMCI$_{\pm\AucNeuroJEPAADNICNvsMCISD}$ & \AucNeuroJEPAAIBLCNvsMCI$_{\pm\AucNeuroJEPAAIBLCNvsMCISD}$ & $^{*}$ & \tie{\AucNeuroJEPAADNICNvsAD$_{\pm\AucNeuroJEPAADNICNvsADSD}$} & \tie{\AucNeuroJEPAAIBLCNvsAD$_{\pm\AucNeuroJEPAAIBLCNvsADSD}$} & $^{*}$ & \AucNeuroJEPAADNIMCIvsAD$_{\pm\AucNeuroJEPAADNIMCIvsADSD}$ & \AucNeuroJEPAAIBLMCIvsAD$_{\pm\AucNeuroJEPAAIBLMCIvsADSD}$ & $^{**}$ \\
NeuroVFM & \AucNeuroVFMADNICNvsMCI$_{\pm\AucNeuroVFMADNICNvsMCISD}$ & \tie{\AucNeuroVFMAIBLCNvsMCI$_{\pm\AucNeuroVFMAIBLCNvsMCISD}$} & $^{*}$ & \AucNeuroVFMADNICNvsAD$_{\pm\AucNeuroVFMADNICNvsADSD}$ & \AucNeuroVFMAIBLCNvsAD$_{\pm\AucNeuroVFMAIBLCNvsADSD}$ & $^{***}$ & \AucNeuroVFMADNIMCIvsAD$_{\pm\AucNeuroVFMADNIMCIvsADSD}$ & \AucNeuroVFMAIBLMCIvsAD$_{\pm\AucNeuroVFMAIBLMCIvsADSD}$ & $^{*}$ \\
AG-JEPA & \tie{\AucAGJEPAADNICNvsMCI$_{\pm\AucAGJEPAADNICNvsMCISD}$} & \AucAGJEPAAIBLCNvsMCI$_{\pm\AucAGJEPAAIBLCNvsMCISD}$ & $^{*}$ & \AucAGJEPAADNICNvsAD$_{\pm\AucAGJEPAADNICNvsADSD}$ & \AucAGJEPAAIBLCNvsAD$_{\pm\AucAGJEPAAIBLCNvsADSD}$ & $^{*}$ & \tie{\AucAGJEPAADNIMCIvsAD$_{\pm\AucAGJEPAADNIMCIvsADSD}$} & \tie{\AucAGJEPAAIBLMCIvsAD$_{\pm\AucAGJEPAAIBLMCIvsADSD}$} & $^{*}$ \\
\rowcolor{oursrow}LURIA & \best{\AucLURIAADNICNvsMCI$_{\pm\AucLURIAADNICNvsMCISD}$} & \best{\AucLURIAAIBLCNvsMCI$_{\pm\AucLURIAAIBLCNvsMCISD}$} & -- & \best{\AucLURIAADNICNvsAD$_{\pm\AucLURIAADNICNvsADSD}$} & \best{\AucLURIAAIBLCNvsAD$_{\pm\AucLURIAAIBLCNvsADSD}$} & -- & \best{\AucLURIAADNIMCIvsAD$_{\pm\AucLURIAADNIMCIvsADSD}$} & \best{\AucLURIAAIBLMCIvsAD$_{\pm\AucLURIAAIBLMCIvsADSD}$} & -- \\
\bottomrule
\end{tabular}
}
\end{table}

We first compare LURIA with the MRI foundation models Neuro-JEPA and NeuroVFM and with AG-JEPA.
As \tableref{tab:diagnosis} shows, LURIA achieves the highest AUROC on every diagnostic task in both cohorts, and all \pvNumSignificant{} paired comparisons are statistically significant (\appendixref{app:pvalues}).
The margins are largest on the two harder tasks.
For early detection of cognitive impairment (CN/MCI), where atrophy is still subtle, LURIA reaches \AucLURIAADNICNvsMCI{} on ADNI and \AucLURIAAIBLCNvsMCI{} on AIBL, 4.3 and 4.2 AUROC points above the next-best MRI model, AG-JEPA on ADNI and NeuroVFM on AIBL.
For separating MCI from dementia (MCI/AD), it reaches \AucLURIAADNIMCIvsAD{} and \AucLURIAAIBLMCIvsAD{}, exceeding the patch-based foundation models Neuro-JEPA and NeuroVFM by at least 9.4 and 12.7 points and AG-JEPA, the best MRI baseline for this task, by 7.9 and 3.5 points.
The lead over patch-based foundation models widens on external AIBL for MCI/AD (9.4 to 12.7 points), while LURIA retains a 4.2-point lead on CN/MCI.
For CN/AD, where atrophy is pronounced, the margins are comparable. Cognitive grounding thus helps most where anatomy is least decisive.

We also compare with AI\_diagnosis, which receives the patient's cognitive test scores alongside the MRI at inference (\appendixref{app:baselines}).
LURIA outperforms it on every task.
On ADNI, AI\_diagnosis receives all 38 cognitive items, including the MMSE and CDR items, yet LURIA is 7.7, 5.3 and 2.1 AUROC points higher for CN/MCI, CN/AD and MCI/AD.
The margin is largest for CN/MCI, the earliest and most difficult stage, suggesting that LURIA's cognitively grounded anatomical representation captures subtle CN/MCI structural differences beyond recorded test scores.
The difference is even larger on AIBL, where only two Logical Memory items are available to AI\_diagnosis: LURIA leads by 14.9 points for CN/MCI and by 9.2 and 7.4 points for CN/AD and MCI/AD.
AI\_diagnosis reads it from the test scores, so its accuracy depends on which tests a patient has completed, and its AUROC falls from ADNI to AIBL by 0.181 for CN/MCI and 0.055 for MCI/AD.
LURIA learns cognition into its MRI representation during pretraining, needs no test at inference, and decreases by 0.109 and 0.002, compared with 0.181 and 0.055 for AI\_diagnosis.
The cognitive tokens carry this information: each encodes one cognitive domain from the brain regions that support it, so that routine MRI alone yields a domain-level cognitive profile.

\subsection{Reading Cognition from MRI}
\label{sec:results-cognition}

\begin{table}[tbp]
\floatconts
  {tab:cognition}%
  {\caption{\textbf{Cognition from MRI}: ridge-probe $R^2$ for the global scores and MAE for the ADNI domain composites ($z$-scores).
  Markers as in \tableref{tab:diagnosis}; $^{\star}$: reference beats the best MRI model.
  Global-score MAE and SDs: \appendixref{app:cognition}.}}%
  {
\setlength{\tabcolsep}{3pt}
\begin{tabular}{lccccccccc}
\toprule
 & \multicolumn{2}{c}{MMSE ($R^2\uparrow$)} & \multicolumn{2}{c}{CDR global ($R^2\uparrow$)} & \multicolumn{5}{c}{Cognitive domains, ADNI (MAE$\downarrow$)} \\
\cmidrule(lr){2-3}\cmidrule(lr){4-5}\cmidrule(lr){6-10}
Model & ADNI & AIBL & ADNI & AIBL & Mem. & Orient. & Exec. & Lang. & Visuo. \\
\midrule
AI\_diagnosis$^\dagger$ & \refwin{0.361} & 0.102 & 0.411 & 0.087 & 0.468 & 0.434 & \refwin{0.381} & \refwin{0.373} & 0.567 \\
\midrule
NeuroJEPA & \tie{0.304} & \tie{0.380} & \tie{0.373} & 0.224 & \tie{0.463} & \tie{0.465} & \best{0.448} & 0.430 & 0.598 \\
NeuroVFM & 0.175 & 0.124 & 0.224 & 0.201 & 0.504 & 0.509 & 0.498 & 0.474 & 0.537 \\
AG-JEPA & 0.257 & 0.365 & 0.307 & \tie{0.260} & 0.475 & 0.495 & 0.505 & \tie{0.423} & \tie{0.525} \\
\rowcolor{oursrow}LURIA & \best{0.357} & \best{0.424} & \best{0.415} & \best{0.375} & \best{0.440} & \best{0.429} & \tie{0.488} & \best{0.392} & \best{0.524} \\
\bottomrule
\end{tabular}
}
\end{table}

Beyond diagnosis, LURIA estimates a patient's cognition from MRI more accurately than every other MRI model, and on the external cohort more accurately than a model given test scores, as \tableref{tab:cognition} shows.
For the global MMSE and CDR scores, it has the highest $R^2$ of all MRI models in both cohorts, 11--44\% above the next-best model, which is Neuro-JEPA in three of the four settings, and on AIBL the lowest MAE of all five models, 1.857 MMSE and 0.250 CDR points, as \tableref{tab:global} shows.
AI\_diagnosis, given the cognitive items of the other tests, matches LURIA on ADNI, but on AIBL, with only two memory items available, its $R^2$ falls to 0.102 and 0.087, against 0.424 and 0.375 for LURIA.
At the domain level, LURIA has the lowest MAE of all MRI models in four of five domains (Neuro-JEPA is best for executive function) and is more accurate than AI\_diagnosis for memory, orientation and visuospatial ability.
Its largest error reductions over the next-best MRI model are 7.7\% for orientation, 7.3\% for language and 5.0\% for memory; orientation and memory rely on the medial temporal lobe and precuneus, which atrophy earliest in AD \citep{Braak_1991}.
LURIA thus provides a domain-level cognitive profile from routine MRI alone, on par with a test-based model when all tests are available and far more accurate given AIBL's two Logical Memory items.
Such a profile can indicate likely affected domains and flag patients for full neuropsychological assessment where testing is unavailable or incomplete.

\subsection{What the Tokens Encode}
\label{sec:results-tokens}

\begin{figure}[tbp]
\floatconts
  {fig:token-comparison}%
  {\caption{\textbf{Readout performance by token type.}
  (a)--(c)~Diagnostic AUROC; (d)--(e)~cognitive-score MAE.
  Points: means; whiskers: $\pm$1 SD; dark outline: best mean per task and cohort.}}%
  {\includegraphics[width=\linewidth]{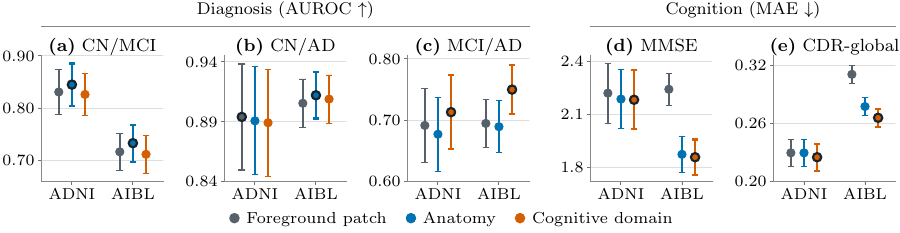}}
\end{figure}

We next ask whether LURIA's anatomy and cognitive tokens make its predictions interpretable.
\figureref{fig:token-comparison} compares probes trained separately on three parts of LURIA's representation: the foreground patches, the anatomy tokens and the cognitive tokens.
Each token type is most informative at a different stage of the disease, mirroring the course of AD.
For separating MCI from dementia (MCI/AD), cognitive tokens give the best readout in both cohorts, with the clearest margin on AIBL, since the two stages differ in the severity of cognitive and functional decline rather than in the presence of atrophy \citep{Albert_2011,McKhann_2011}.
For CN/AD, where atrophy is marked, all three readouts perform comparably.
Cognitive tokens also give the lowest MMSE and CDR-global error in both cohorts, and on AIBL both token types clearly reduce the patch-readout error, so these compact summaries transfer across cohorts better than averaged patch features.

\begin{figure}[tbp]
\floatconts
  {fig:attention}
  {\caption{\textbf{Attention of LURIA's cognitive tokens, one MCI subject per domain.} Heatmaps show final-layer attention on sagittal, coronal and axial slices. LURIA needs no segmentation or cognitive test to produce these maps.}}
  {\includegraphics[width=\linewidth]{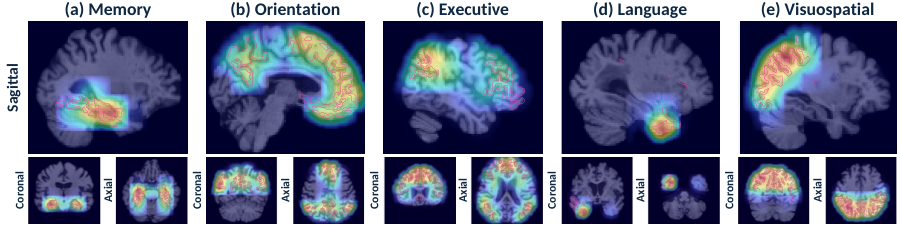}}
\end{figure}

We further assess where the cognitive tokens draw this information from by visualising their final-layer attention maps, shown for one MCI subject per domain in \figureref{fig:attention}.
Each token concentrates within the regions of its domain: the memory token on the hippocampus and the surrounding medial temporal lobe, the visuospatial token on superior parietal cortex, and the orientation and executive tokens on medial and lateral frontoparietal cortex.
The one exception is the language token, which focuses on the anterior temporal lobe instead of the perisylvian regions of its guidance.
This still fits its composite, which is built mainly from naming and category-fluency tests that depend on the anterior temporal lobe.
Together, the token readouts and attention maps show that LURIA is interpretable by design: anatomy tokens tie each prediction to the structures affected first in AD, and cognitive tokens tie each domain estimate to the regions that support it, so a clinician can see which anatomy underlies every result.
\section{Ablation Studies}
\label{sec:ablations}

\tableref{tab:loss-ablation} compares LURIA with three variants pretrained on ADNI, each without one form of grounding.
\textbf{Anatomy tokens.}
Removing the anatomy tokens and their losses (W/o Anatomy row) lowers AUROC most for CN/MCI, by 7.0 points, against 3.4 for CN/AD and 4.2 for MCI/AD.
At this stage cognitive changes are still subtle and the evidence lies in subtle medial temporal atrophy, which cognitive tokens alone do not recover.
\textbf{Cognitive tokens.}
Removing the cognitive tokens and their losses (W/o Cognitive row) lowers AUROC most for MCI/AD, by 7.9 points, against 4.3 for CN/MCI and 1.7 for CN/AD.
Medial temporal atrophy is already present in MCI and progresses gradually \citep{jack2013tracking}, so anatomy alone separates MCI from dementia poorly; the cognitive tokens add how far each domain has declined, the clinical criterion for dementia \citep{McKhann_2011}.
\textbf{Regional guidance.}
The W/o Cog.\ Attn.\ row removes only the guidance loss $\Lattnd$, lowering AUROC by 2.6, 1.5 and 0.8 points for CN/MCI, CN/AD and MCI/AD.
Relative to the W/o Cognitive row, unguided cognitive tokens raise MCI/AD from 0.676 to 0.747 but CN/MCI only from 0.804 to 0.821: scores capture how severe decline is, and guidance where it begins.
The components are therefore complementary: anatomy tokens and guidance matter most for early detection, cognitive tokens for separating MCI from dementia, and only the full model is best on every task.

\begin{table}[tbp]
\floatconts
  {tab:loss-ablation}%
  {\caption{\textbf{Loss ablation on ADNI.} Checked boxes mark included losses; entries are AUROC with SD as subscript.}}%
  {\setlength{\tabcolsep}{0.1pt}
\newcommand{\lossbest}[1]{\settowidth{\dimen0}{$#1$}\edef\scorewidth{\the\dimen0}\resizebox{\scorewidth}{\height}{\boldmath$#1$}}
\newcommand{\losschecked}{\ooalign{\hfil$\square$\hfil\cr\hfil\raisebox{.12ex}{\scalebox{.6}{$\checkmark$}}\hfil\cr}}
\begin{tabular*}{\linewidth}{@{\extracolsep{\fill}}l*{4}{c}@{}*{7}{c}@{}}
\toprule
 & \multicolumn{8}{c}{Pretraining losses} & \multicolumn{3}{c}{ADNI AUROC} \\
\cmidrule(lr){2-9}\cmidrule(l){10-12}
Description & $\Lpp$ & $\Lpaa$ & $\Lpad$ & \multicolumn{2}{c}{$\Lap$} & $\Lattna$ & $\Lattnd$ & $\Lscore$ & CN/MCI & CN/AD & MCI/AD \\
\cmidrule(lr){5-6}
 & & & & {\footnotesize Anat.} & {\footnotesize Cog.} & & & & & & \\
\midrule
W/o Anatomy & \losschecked & $\square$ & \losschecked & $\square$ & \losschecked & $\square$ & \losschecked & \losschecked & $0.777_{\pm0.044}$ & $0.872_{\pm0.047}$ & $0.713_{\pm0.060}$ \\
W/o Cognitive & \losschecked & \losschecked & $\square$ & \losschecked & $\square$ & \losschecked & $\square$ & $\square$ & $0.804_{\pm0.046}$ & $0.889_{\pm0.047}$ & $0.676_{\pm0.060}$ \\
W/o Cog.\ Attn. & \losschecked & \losschecked & \losschecked & \losschecked & \losschecked & \losschecked & $\square$ & \losschecked & $0.821_{\pm0.044}$ & $0.891_{\pm0.048}$ & $0.747_{\pm0.058}$ \\
\rowcolor{oursrow}
LURIA & \losschecked & \losschecked & \losschecked & \losschecked & \losschecked & \losschecked & \losschecked & \losschecked & \lossbest{0.847_{\pm0.042}} & \lossbest{0.906_{\pm0.039}} & \lossbest{0.755_{\pm0.054}} \\
\bottomrule
\end{tabular*}
}
\end{table}
\FloatBarrier

\section{Conclusion}
\label{sec:conclusion}
We presented LURIA, a cognition-aware, anatomy-guided JEPA that brings neuropsychological assessment into brain MRI pretraining: alongside anatomy tokens for the earliest-affected structures, it learns one cognitive token per domain, supervised by cognitive scores and guided towards the regions of that domain, and needs only MRI at inference.
LURIA achieves the highest AUROC on every diagnostic task in both cohorts, with its largest margins over the foundation models at the CN/MCI and MCI/AD boundaries, and retains its lead across all tasks on external AIBL (up to 12.7 AUROC points over patch-based foundation models) despite pretraining on far less data.
Compared with a model given test scores at inference, LURIA achieves higher AUROC on every diagnostic task, by up to 14.9 AUROC points on AIBL, where it also estimates global cognition with more than four times its $R^2$.
Anatomy tokens are most informative for early detection and cognitive tokens for separating MCI from dementia, and together they give a domain-level cognitive profile from routine MRI alone that can complement neuropsychological assessment where full testing is unavailable.
LURIA is pretrained on a single research cohort and encodes each scan independently; future work will extend it to longitudinal data, to more diverse clinical populations and to other neurodegenerative diseases.

\midlacknowledgments{%
\begin{itemize}[leftmargin=*,topsep=2pt,itemsep=2pt,parsep=0pt]
\item Data used in preparation of this article were obtained from the Alzheimer's Disease Neuroimaging Initiative (ADNI) database (\url{adni.loni.usc.edu}).
As such, the investigators within the ADNI contributed to the design and implementation of ADNI and/or provided data but did not participate in the analysis or writing of this report.
A complete listing of ADNI investigators can be found at: \url{http://adni.loni.usc.edu/wp-content/uploads/how_to_apply/ADNI_Acknowledgement_List.pdf}.
\item Data collection and sharing for the Alzheimer's Disease Neuroimaging Initiative (ADNI) is funded by the National Institute on Aging (National Institutes of Health Grant U19AG024904).
The grantee organization is the Northern California Institute for Research and Education.
In the past, ADNI has also received funding from the National Institute of Biomedical Imaging and Bioengineering, the Canadian Institutes of Health Research, and private sector contributions through the Foundation for the National Institutes of Health (FNIH) including generous contributions from the following: AbbVie, Alzheimer's Association; Alzheimer's Drug Discovery Foundation; Araclon Biotech; BioClinica, Inc.; Biogen; Bristol-Myers Squibb Company; CereSpir, Inc.; Cogstate; Eisai Inc.; Elan Pharmaceuticals, Inc.; Eli Lilly and Company; EuroImmun; F.~Hoffmann-La Roche Ltd and its affiliated company Genentech, Inc.; Fujirebio; GE Healthcare; IXICO Ltd.; Janssen Alzheimer Immunotherapy Research \& Development, LLC.; Johnson \& Johnson Pharmaceutical Research \& Development LLC.; Lumosity; Lundbeck; Merck \& Co., Inc.; Meso Scale Diagnostics, LLC.; NeuroRx Research; Neurotrack Technologies; Novartis Pharmaceuticals Corporation; Pfizer Inc.; Piramal Imaging; Servier; Takeda Pharmaceutical Company; and Transition Therapeutics.
\item Data used in the preparation of this article was obtained from the Australian Imaging Biomarkers and Lifestyle flagship study of ageing (AIBL) funded by the Commonwealth Scientific and Industrial Research Organisation (CSIRO) which was made available at the ADNI database (\url{www.loni.usc.edu/ADNI}).
The AIBL researchers contributed data but did not participate in analysis or writing of this report.
AIBL researchers are listed at \url{data.aibl.org.au/adni/}.
\end{itemize}}

\bibliography{references}

\clearpage
\appendix

\section{Extended related work}
\label{app:related}
The main text summarises prior work in one paragraph (\sectionref{sec:related}); this section reviews it in detail.

\noindent\textbf{Self-supervised representation learning for brain MRI.}
Self-supervised methods learn representations without labels, either by matching augmented views of an image \citetext{\citealp{grill2020bootstraplatentnewapproach,oquab2024dinov2}; \citetalias{singh2024coboom}} or by reconstructing masked content \citep{he2022mae}.
Joint-embedding predictive architectures (JEPAs) instead predict the latent representations of masked regions \citep{assran2023ijepa}, and V-JEPA and V-JEPA 2 extend this objective to video by predicting masked spatiotemporal regions \citep{bardes2024vjepa,assran2025vjepa2}, showing that latent prediction extends beyond 2D images to higher-dimensional inputs, the setting of 3D MRI.
In 3D medical imaging, these objectives have been adapted through restoration, contrastive and volume-level pretraining \citep{zhou2021modelsgenesis,tang2022swinssl,wu2024voco,wu2026voco}.
Brain MRI foundation models apply these objectives at scale.
Neuro-JEPA \citep{huang2026neurojepa} and NeuroVFM \citep{kondepudi2026neurovfm} use JEPA pretraining; BrainIAC \citep{tak2026brainiac} and a SimCLR-based model \citep{kaczmarek2025simclr} use contrastive learning; BrainDINO \citep{wu2026braindino} uses self-distillation; BrainMVP \citep{rui2025brainmvp} and Alcmaeon \citep{mamalakis2026alcmaeon} use multi-sequence and continual pretraining; and BrainSegFounder \citep{cox2024brainsegfounder} uses segmentation pretraining.
These models follow general-purpose pretraining objectives: Neuro-JEPA and NeuroVFM learn patch representations by predicting masked patches in latent space, and the other models use contrastive, self-distillation, reconstruction or segmentation objectives.
Brain-ID learns contrast-agnostic anatomical features from synthetic images \citep{liu2024brainid}.
AG-JEPA \citep{singh2026ag} brings specific structures into pretraining, with one token for each structure affected earliest in AD, which improves early-stage discrimination.
None of these pretraining objectives uses clinical information such as cognitive assessments for dementia.
LURIA introduces it through cognitive tokens during pretraining, while keeping the anatomy tokens of AG-JEPA.

\noindent\textbf{Predicting diagnosis and cognition from brain MRI.}
Many studies train a dedicated task-specific model on structural MRI for each clinical task.
\citet{wen2020cnnad} benchmark supervised classifiers that separate CN, MCI and AD from T1-weighted scans, and \citet{qiu2020interpretable} add patient-specific maps of disease probability that show which regions drive the prediction.
\citet{stonnington2010predicting} predict cognitive test scores such as the MMSE and ADAS-Cog from the scan, and \citet{zhang2012multimodal} and \citet{liu2019joint} predict them jointly with the diagnosis, adding PET and CSF biomarkers or demographic information, respectively.
Other studies use cognition more directly.
\citet{qiu2022alzheimer} and \citet{xue2024ai} combine MRI with demographics, medical history and neuropsychological test scores in multimodal models that diagnose dementia and, in the latter, its underlying causes.
\citet{guan2021mri} distil a teacher trained on MRI and clinical scores into an MRI-based student that predicts conversion from MCI to AD.
\citet{giorgio2020modelling} apply metric learning to baseline cognitive and biological data to derive individualised prognostic scores of future decline, and \citet{manassehlewis2024neurocognitive} use a single cognitive score to regularise the latent space of an MRI encoder for diagnosis.
Global scores such as the MMSE and CDR summarise impairment in one number, yet their items probe distinct cognitive domains, so the same total can reflect decline in different cognitive domains.
Domain-level scores make this structure explicit: \citet{crane2012memory}, \citet{gibbons2012executive} and \citet{choi2020language} derive ADNI composite scores for memory, executive function, language and visuospatial ability, and \citet{garciagutierrez2025deep} predict decline in these domains by combining MRI with PET, neuropsychological and demographic data.
\citet{young2018sustain} infer subtypes and stages of atrophy from cross-sectional data, and in the TADPOLE challenge \citep{marinescu2021tadpole}, no method forecast ADAS-Cog13 significantly better than chance.
These approaches either train a model for each task or need test scores at inference.
LURIA instead learns one token per cognitive domain during pretraining, so routine MRI alone yields a domain-level cognitive profile without any test.
Because each token is also guided towards the regions that support its domain, every estimate can be traced to the anatomy behind it.
Unlike concept bottleneck models, which make predictions interpretable by first predicting human-defined concepts \citep{koh2020concept}, the cognitive tokens are learned during pretraining and read out by linear probes, without constraining any single task.

\section{Coverage matrix and grounding targets}
\label{app:coverage}

\subsection{Definition}
\label{app:coverage-def}

Each preprocessed volume is divided into non-overlapping $12^3$-voxel patches, giving an $8\times9\times8$ grid of $N=576$ patches.
For anatomy region $r$, average-pooling its binary FastSurfer mask over each patch gives the occupancy $\rho_{r,n}\in[0,1]$, the fraction of patch $n$ that belongs to the region.
Dividing by the row sum changes the reference from the patch to the region,
\begin{equation}
C_{r,n}=\frac{\rho_{r,n}}{\sum_{m}\rho_{r,m}},
\end{equation}
so that $C_{r,n}$ is the fraction of region $r$ that lies in patch $n$ and each row sums to one.
Applied to the target-encoder patch embeddings, $C$ maps the $N\times D$ patch representation to $R$ regional summaries,
\[
z^{\mathrm{reg}}_{g,r}=\mathrm{LN}\Big(\sum_n C_{r,n}\,\mathrm{LN}(z_{g,n})\Big).
\]

\noindent\textbf{Worked example.}
\tableref{tab:coverage-example} shows one row of $C$ for an illustrative region of 3{,}000 voxels that intersects five patches of 1{,}728 voxels each.
The region occupies at most two thirds of any patch, yet its regional summary draws on all five, $z^{\mathrm{reg}}_{g,r}\propto0.367\,z_A+0.283\,z_B+0.200\,z_C+0.117\,z_D+0.033\,z_E$ before layer normalisation; the remaining 571 patches receive zero weight.

\begin{table}[htbp]
\floatconts
  {tab:coverage-example}%
  {\caption{\textbf{Illustrative coverage-matrix row.} Occupancy is a patch fraction; $C_{r,n}$ is a region fraction and sums to one.}}%
  {\begin{tabular}{lrrr}
  \toprule
  Patch & Region voxels & Occupancy $\rho_{r,n}$ & $C_{r,n}$ \\
  \midrule
  $A$ & 1{,}100 & 0.637 & 0.367 \\
  $B$ & 850 & 0.492 & 0.283 \\
  $C$ & 600 & 0.347 & 0.200 \\
  $D$ & 350 & 0.203 & 0.117 \\
  $E$ & 100 & 0.058 & 0.033 \\
  \midrule
  Total & 3{,}000 & --- & 1.000 \\
  \bottomrule
  \end{tabular}}
\end{table}

\noindent\textbf{Why soft weights.}
Assigning each region only to its most occupied patch would keep patch $A$ and discard almost two thirds of the region.
Soft weights matter most for thin or elongated structures such as the entorhinal cortex and the temporal horn, which spread over several patches at low occupancy.
Because a heavily weighted patch can still contain surrounding tissue, the regional target is a soft neighbourhood summary; the attention losses complement it by constraining where each token gathers its information.

\subsection{Anatomical attention}
\label{app:attention-example}

Consider a token whose region covers three of four context patches with $t_r=(0.5,\,\allowbreak0.3,\,\allowbreak0.2,\,\allowbreak0)$.
If the token attends uniformly, $\phi_r=(0.25,\allowbreak0.25,\allowbreak0.25,\allowbreak0.25)$, the cross-entropy is $-\sum_i t_{r,i}\log\phi_{r,i}=\log4\approx1.39$.
If its attention matches the target, $\phi_r=t_r$, the loss falls to the entropy of $t_r$, about $1.03$, its minimum; attention placed on the fourth patch, outside the region, is never rewarded.
For the overlap term, two tokens with identical maps $\phi_r=\phi_s=t_r$ give $\langle\phi_r,\phi_s\rangle=0.38$, whereas tokens attending to disjoint patches give $0$.
The overlap weight, given in \tableref{tab:training}, is set much smaller than the alignment weight, so that tokens of adjacent regions may still share boundary patches.

\subsection{Anatomy coverage and context sampling}
\label{app:context}

Region-aware context sampling decides which patches the context encoder sees, so that the anatomy tokens have visible evidence to attend to while their regions remain hard to predict.
Block masking alone can hide a small structure entirely or reveal most of it, so each mask is redrawn as in~(iii) below; the remaining context patches are drawn from the rest of the brain, and all other patches become prediction targets.
The anatomy coverage enters training in three places.
(i)~The regional targets of $\Lar$ pool all patches of the target encoder, not only the masked ones.
(ii)~The attention target $t_r$ of $\Lattna$ restricts $C_r$ to the context patches and renormalises it.
(iii)~Context sampling uses the anatomy union $U=\{n:\max_r\rho_{r,n}\geq0.01\}$: about a quarter of $U$, $q=\mathrm{round}(0.25\,|U|)$ clipped to the feasible range, is assigned to the 144 context patches, the remaining context patches are drawn from outside $U$, and all other patches become the 432 targets.
Because the quota applies to the regions jointly, a particular region can still lack visible patches in a given draw, and its attention term is then skipped.

\noindent\textbf{Worked example.}
Suppose the five anatomy regions jointly cover $|U|=60$ of the 576 patches.
The redraw places $q=\mathrm{round}(0.25\times60)=15$ of them in the context, fills the remaining $144-15=129$ context positions with patches drawn from outside $U$, and assigns the other $45$ regional patches, together with all remaining patches, to the $432$ targets.
The quota $q$ is clipped to $[\max(|U|-432,0),\,\min(|U|,144)]$ so that both sets keep their sizes.
Since the 15 visible regional patches are drawn from the union, a small region such as the temporal horn may receive none in a given draw; its attention term is then excluded for that scan, whereas its alignment target, which pools the full patch grid, is unaffected.

\subsection{Validity and edge cases}
\label{app:validity}

Coverage is recomputed for every scan from its segmentation and is sparse, since each region intersects few patches.
An anatomy row with zero total occupancy, or with no visible coverage, is excluded from the region-averaged losses.
Domain guidance for a scan is used only when every label of the domain is present in its segmentation and the thresholded coverage over the context patches is non-zero; this check is independent of whether the scan's cognitive scores are observed.
Segmentation is needed only to build these training targets and is never an input to the encoder.

\section{Cognitive domain grounding details}
\label{app:details}

\subsection{Cognitive items and composites}
\label{app:composites}

\tableref{tab:items} lists the 38 ADNI items and their assignment to the five cognitive domains.

\begin{table}[htbp]
\floatconts
  {tab:items}%
  {\caption{\textbf{Cognitive items per domain.} The 38 ADNI items are $z$-scored with training statistics and signed so that higher is better ($-$: higher raw score is worse); each composite is the mean of its observed items.}}%
  {\begin{tabular}{p{0.2\linewidth}p{0.74\linewidth}}
  \toprule
  Domain ($n$) & Items \\
  \midrule
  Memory (12) & Logical Memory immediate and delayed; RAVLT learning, post-interference, delayed and recognition; MMSE registration and recall; ADAS word recall$^-$, delayed recall$^-$ and recognition$^-$; CDR memory$^-$ \\
  Orientation (4) & MMSE time and place orientation; CDR orientation$^-$; ADAS orientation$^-$ \\
  Executive function/ attention (9) & Trail Making A$^-$ and B$^-$; digit span forward and backward; digit symbol; clock drawing; MMSE attention; ADAS cancellation$^-$; CDR judgment$^-$ \\
  Language (10) & Boston Naming; animal and vegetable fluency; MMSE language; ADAS commands$^-$, naming$^-$, praxis$^-$, comprehension$^-$, word finding$^-$ and spoken language$^-$ \\
  Visuospatial (3) & Clock copying; MMSE design copy; ADAS construction$^-$ \\
  \bottomrule
  \end{tabular}}
\end{table}

\noindent\textbf{Composite construction.}
For item $j$ of subject $b$ with raw score $x_{b,j}$, the standardised value is $z_{b,j}=s_j\,(x_{b,j}-\mu_j)/\sigma_j$, where $\mu_j$ and $\sigma_j$ are the mean and standard deviation of the item over training subjects and $s_j\in\{+1,-1\}$ makes higher values mean better cognition; \tableref{tab:items} gives the sign of each item.
The composite of domain $k$ is the mean over observed items, $c_{b,k}=\sum_{j\in k}m_{b,j}z_{b,j}/\sum_{j\in k}m_{b,j}$, where $m_{b,j}$ indicates that item $j$ was recorded; it is treated as missing when $\sum_{j\in k}m_{b,j}=0$.
Statistics are fitted on training subjects only and then fixed, and items never observed or constant in the training data are excluded.

\subsection{Support regions of the cognitive domains}
\label{app:regions}

Labels follow the FreeSurfer subcortical and Desikan--Killiany cortical conventions and are bilateral unless stated.
\emph{Memory}: hippocampus, amygdala, entorhinal, parahippocampal and fusiform cortex.
\emph{Orientation}: hippocampus, precuneus, inferior parietal, superior frontal and medial orbitofrontal cortex.
\emph{Executive function/attention}: caudal and rostral middle frontal, superior frontal, lateral and medial orbitofrontal, pars opercularis, triangularis and orbitalis, rostral and caudal anterior cingulate, posterior cingulate, precuneus, and inferior and superior parietal cortex.
\emph{Language} (left hemisphere): pars opercularis and triangularis, superior, middle and inferior temporal, and supramarginal cortex.
\emph{Visuospatial}: superior and inferior parietal, supramarginal, precuneus and lateral occipital cortex.

\subsection{Cognitive-domain coverage}
\label{app:domain-coverage}

For cognitive domain $k$ with support regions $\mathcal{S}_k$ (\appendixref{app:regions}), $\rho_{k,n}$ is the fraction of patch $n$ whose label belongs to $\mathcal{S}_k$.
Cortical support regions are thin ribbons that touch many patches marginally, so we keep only substantially covered patches, $v_{k,n}=\rho_{k,n}\,\mathbb{1}[\rho_{k,n}\geq0.10]$, and normalise $v_k$ over the context patches to obtain the target $t_k$ of $\Lattnd$.
Unlike the anatomy coverage, this target retains the occupancy magnitudes of the patches it keeps.

\section{Data and evaluation}
\label{app:data}

\subsection{Datasets and preprocessing}
\label{app:datasets}

\begin{table}[htbp]
\floatconts
  {tab:datasets}%
  {\caption{\textbf{Datasets.} ADNI1: MPRAGE pre-processed by ADNI (gradient-warp, B1 and N3 correction), registered to the MNI atlas and split 80/20 by subject (seed 42). Counts: total (CN/MCI/AD), by diagnosis at the first scan.}}%
  {\begin{tabular}{>{\raggedright\arraybackslash}p{0.14\linewidth}>{\raggedright\arraybackslash}p{0.17\linewidth}>{\raggedright\arraybackslash}p{0.16\linewidth}>{\raggedright\arraybackslash}p{0.20\linewidth}>{\raggedright\arraybackslash}p{0.16\linewidth}}
  \toprule
  Cohort & Role & Subjects & Scans & Cognitive targets \\
  \midrule
  ADNI1 training and validation & LURIA pretraining (460 training, 80 validation subjects); probe fitting & 540\newline(149/262/129) & 2{,}523\newline(727/1{,}350/446) & 38 items, 5 domain composites, MMSE, CDR \\
  ADNI1 test & Internal evaluation & 135\newline(38/65/32) & 629\newline(194/324/111) & 5 domain composites, MMSE, CDR \\
  AIBL & External evaluation, no refitting & 527\newline(362/78/87) & 1{,}023\newline(757/128/138) & MMSE, CDR \\
  \bottomrule
  \end{tabular}}
\end{table}

\noindent\textbf{Cohorts and split.}
ADNI1 provides 3{,}152 T1-weighted MPRAGE scans from 675 subjects acquired between 2005 and 2010, as summarised in \tableref{tab:datasets}.
The 80/20 subject-level split (seed 42) assigns 540 subjects to training and validation and 135 to testing. For LURIA pretraining, 460 subjects are used for training and 80 are held out for validation. Downstream probes are fitted on eligible subjects from the full training and validation set.
AIBL provides 1{,}023 scans from 527 subjects and is used only for external evaluation.

\noindent\textbf{Preprocessing.}
ADNI1 scans are taken in their ADNI-preprocessed form, with gradient-warp, B1 non-uniformity and N3 bias-field correction. Scans are registered to the MNI atlas using ANTs and skull-stripped with HD-BET.
FastSurfer \citep{henschel2020fastsurfer} segmentations of the same registered volumes are resampled to the image grid with nearest-neighbour interpolation.
Each volume is then cropped to its foreground (intensities above zero, with a 4-voxel margin), padded or cropped to $180\times216\times180$ voxels, resized to $100\times120\times100$ (trilinear for images, nearest-neighbour for labels), and centre-cropped to $96\times108\times96$.
Intensities are rescaled to $[0,1]$ between the 0.5th and 99.5th percentiles of each volume.
The result is divided into $12^3$-voxel patches, giving an $8\times9\times8$ grid of $N=576$ patches.

\noindent\textbf{Quality control.}
Two ADNI scans failed quality control and are excluded, and two scans with an empty foreground are excluded from the cognitive-domain evaluation for every model.

\subsection{Downstream tasks}
\label{app:tasks}

\tableref{tab:tasks} lists the ten downstream tasks, their metrics and the number of subjects used to fit and evaluate the probes.
The three task groups probe complementary aspects of the representation.
\emph{Diagnosis} spans the clinical continuum: CN vs.\ MCI targets early detection, when atrophy is still subtle and largely confined to medial temporal structures and when intervention may be most beneficial; CN vs.\ AD tests established neurodegeneration; and MCI vs.\ AD separates the MCI stage from dementia, by which point atrophy has spread into the neocortex \citep{Braak_1991,Albert_2011}.
\emph{Global cognition} asks whether the representation tracks overall severity on the MMSE and CDR, the scales used to stage patients in the clinic and in trials \citep{Folstein_1975,Morris_1993}.
\emph{Cognitive domains} go further and ask which abilities are affected.
Brain MRI foundation models are typically evaluated on diagnostic labels rather than domain-level cognition \citep{huang2026neurojepa,kondepudi2026neurovfm,tak2026brainiac}, so these tasks directly test what LURIA's cognitive tokens add to the anatomy tokens it inherits from AG-JEPA: anatomy tokens are expected to matter most at the CN/MCI boundary, and cognitive tokens for domain-level profiles and later stages.
Diagnostic tasks use all subjects with the two relevant diagnoses; cognitive tasks use subjects with a recorded target, so their counts differ.

\begin{table}[htbp]
\floatconts
  {tab:tasks}%
  {\caption{\textbf{Downstream tasks.} Subjects for probe training on ADNI and evaluation on ADNI and AIBL; diagnosis counts as total (negative/positive). Pooled DeLong tests use \PvNCNvsMCI{} (CN/MCI), \PvNCNvsAD{} (CN/AD) and \PvNMCIvsAD{} (MCI/AD) subjects.}}%
  {\begin{tabular}{>{\raggedright\arraybackslash}p{0.17\linewidth}>{\raggedright\arraybackslash}p{0.12\linewidth}>{\raggedright\arraybackslash}p{0.17\linewidth}>{\raggedright\arraybackslash}p{0.17\linewidth}>{\raggedright\arraybackslash}p{0.17\linewidth}}
  \toprule
  Task & Metric & ADNI probe training & ADNI test & AIBL \\
  \midrule
  \multicolumn{5}{l}{\emph{Diagnosis}} \\
  CN vs.\ MCI & AUROC & 411 & 103\newline(\NADNICNvsMCINeg/\NADNICNvsMCIPos) & 440\newline(\NAIBLCNvsMCINeg/\NAIBLCNvsMCIPos) \\
  CN vs.\ AD & AUROC & 278 & 70\newline(\NADNICNvsADNeg/\NADNICNvsADPos) & 449\newline(\NAIBLCNvsADNeg/\NAIBLCNvsADPos) \\
  MCI vs.\ AD & AUROC & 391 & 97\newline(\NADNIMCIvsADNeg/\NADNIMCIvsADPos) & 165\newline(\NAIBLMCIvsADNeg/\NAIBLMCIvsADPos) \\
  \multicolumn{5}{l}{\emph{Global cognition}} \\
  MMSE (0--30) & MAE, $R^2$ & 343 & 87 & 524 \\
  CDR global (0--3) & MAE, $R^2$ & 539 & 135 & 525 \\
  \multicolumn{5}{l}{\emph{Cognitive domains (composite $z$-scores)}} \\
  Memory, orientation, executive & MAE & 350 each & 88 & --- \\
  Language, visuospatial & MAE & 347 each & 88 & --- \\
  \bottomrule
  \end{tabular}}
\end{table}

\subsection{Evaluation protocol}
\label{app:subject-eval}

We evaluate frozen representations with linear probes: class-balanced logistic regression for diagnosis and ridge regression for cognitive targets, with regularisation chosen by 5-fold cross-validation on the ADNI probe training set, as listed in \tableref{tab:training}.
Probes fitted on ADNI are applied unchanged to AIBL, and LURIA's readout is described in \appendixref{app:readouts}.
Most subjects contribute several longitudinal scans, on average 4.7 per ADNI subject and 1.9 per AIBL subject, and every model is evaluated once per subject.
For the MRI encoders, LURIA and the baselines Neuro-JEPA, NeuroVFM and AG-JEPA, the scan-level features of each subject are averaged before the linear probes are fitted and applied.
The multimodal reference produces scan-level class probabilities, which are instead averaged per subject.
Each subject carries a single diagnostic label, assigned at the first scan and identical across its scans; we verified this for every ADNI and AIBL subject.
All uncertainties are standard deviations over 1{,}000 subject-level bootstrap resamples of the test set (conditional on the fitted probes), and paired comparisons use DeLong tests (\appendixref{app:pvalues}).

\subsection{LURIA readouts}
\label{app:readouts}

In the main diagnosis and cognition comparisons, the LURIA probe uses the mean of all tokens from the frozen encoder. We evaluate individual tokens and token categories separately to examine what each contributes. These task-wise analyses do not determine the main readout.

\subsection{Implementation details}
\label{app:hparams}

\tableref{tab:hparams} lists the architecture of LURIA, and \tableref{tab:training} its training settings and those of the downstream probes.

\begin{table}[tbp]
\floatconts
  {tab:hparams}%
  {\caption{\textbf{LURIA architecture and context sampling.}}}%
  {\begin{tabular}{l>{\raggedright\arraybackslash}p{0.64\linewidth}}
  \toprule
  \multicolumn{2}{l}{\emph{Encoder}} \\
  Backbone & Randomly initialised 3D ViT-B: 12 blocks, width 768, 12 heads, MLP width 3{,}072 \\
  Mixture of experts & blocks 1, 3, 5, 7, 9, 11; 16 routed experts (top-6, width 384) and a shared expert path of width 768 \\
  Positions & 3D rotary embeddings on patch tokens; prefix tokens unrotated \\
  Input and patches & $96\times108\times96$ voxels; $12^3$ patches; $8\times9\times8=576$ patches \\
  Prefix tokens & 5 cognitive + 5 anatomy, prepended once before the first block; truncated-normal init., s.d.\ 0.02 \\
  \midrule
  \multicolumn{2}{l}{\emph{Masking and context sampling}} \\
  Block masking & 16 blocks; 75\% of patches masked (144 context, 432 target); spatial scale 0.2--0.5; aspect ratio 0.75--1.5; minimum foreground fraction 0.10 \\
  Region-aware redraw & anatomy union: patches with occupancy $\geq0.01$; about 25\% of the union kept in the context \\
  \midrule
  \multicolumn{2}{l}{\emph{Predictors and heads}} \\
  Predictors & patch-to-patch, token-to-patch, patch-to-token: 4 pre-norm transformer layers, width 384, 12 heads, MLP width 1{,}536, dropout 0.1 \\
  Region projector & shared MLP 768--384--768 (GELU) \\
  Score head & dropout 0.1, shared layer norm, one linear map per domain \\
  Targets & layer-normalised (non-affine) target-encoder features with stop-gradient \\
  \bottomrule
  \end{tabular}}
\end{table}

\begin{table}[tbp]
\floatconts
  {tab:training}%
  {\caption{\textbf{LURIA training and probe settings.}}}%
  {\begin{tabular}{l>{\raggedright\arraybackslash}p{0.64\linewidth}}
  \toprule
  \multicolumn{2}{l}{\emph{Objective}} \\
  Loss weights & latent prediction terms 1; $\lambda_{\mathrm{ar}}=\lambda_{\mathrm{s}}=1$; $\lambda_a=\lambda_d=0.5$; $\lambda_{\mathrm{ov}}=0.01$ \\
  Grounding ramp $r(e)$ & cosine from 0.1 (epoch $\leq20$) to 1 (epoch $\geq120$), applied to $\Lar$, $\Lattna$, $\Lattnd$ \\
  Attention targets & final encoder layer, averaged over heads; cognitive coverage threshold 0.10 \\
  \midrule
  \multicolumn{2}{l}{\emph{Optimisation}} \\
  Optimiser & AdamW, $\beta=(0.9,0.999)$, $\epsilon=10^{-8}$; weight decay 0.05 on weight matrices; gradient clipping 1.0 \\
  Learning rate & $3\times10^{-5}$, backbone $9\times10^{-6}$; constant \\
  Target encoder & exponential moving average, momentum 0.99925 (constant) \\
  Schedule & 300 epochs (9{,}900 steps); batch 64 (32 per GPU, 2 NVIDIA B200 GPUs); bfloat16; seed 42 \\
  \midrule
  \multicolumn{2}{l}{\emph{Downstream probes}} \\
  Features & frozen; averaged per subject; standardised on the ADNI probe training set \\
  Diagnosis & class-balanced logistic regression; $C\in\{10^{-3},10^{-2},\dots,10^{2}\}$; 5-fold stratified CV on balanced accuracy; seed 42 \\
  Regression & ridge; 15 penalties in $[10^{-2},10^{5}]$; 5-fold CV; seed 42 \\
  Uncertainty & 1{,}000 subject-level bootstrap resamples of the test set; seed 42 \\
  \bottomrule
  \end{tabular}}
\end{table}

\subsection{Baselines and pretraining scale}
\label{app:baselines}

Neuro-JEPA and NeuroVFM are evaluated with their released weights, and AG-JEPA after pretraining on the ADNI training scans.
Each uses one fixed readout: the mean of its foreground patch tokens, or of all its tokens for NeuroVFM.
The multimodal reference, AI\_diagnosis \citep{xue2024ai}, combines a SwinUNETR MRI encoder with a transformer over the same 38 cognitive items used to build LURIA's composites.
For each diagnostic task we report the better of its fusion and linear-probe variants. For cognitive score prediction, the reference probe combines MRI features with permitted cognitive items: it excludes all MMSE items for MMSE, all CDR items for CDR global, and all items in the target domain for each domain composite. The target score is never an input, and excluded items supply no missingness indicators. On AIBL, the only available cognitive inputs are the two Logical Memory items.
\figureref{fig:pretraining-scale} compares dataset sizes. The Neuro-JEPA and NeuroVFM pretraining datasets contain approximately 615 and 2{,}080 times as many images, respectively, as LURIA's ADNI training and validation set.

\begin{figure}[htbp]
\floatconts
  {fig:pretraining-scale}
  {\caption{\textbf{Dataset sizes} (log scale): foundation pretraining for Neuro-JEPA and NeuroVFM \citep{huang2026neurojepa,kondepudi2026neurovfm} and ADNI pretraining for AG-JEPA and LURIA. LURIA's 2{,}523 scans come from 460 training subjects and 80 validation subjects, as in \tableref{tab:datasets}.}}
  {\includegraphics[width=0.85\linewidth]{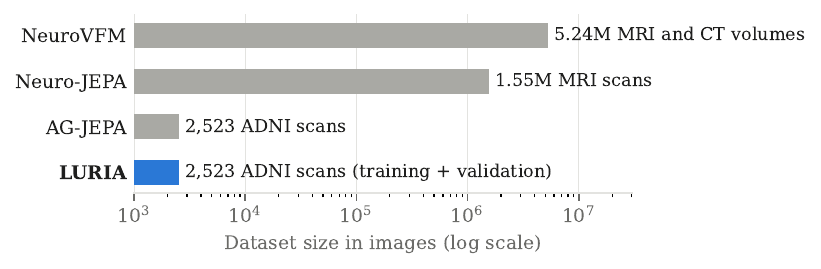}}
\end{figure}

\section{Additional results}
\label{app:results}

\subsection{Paired significance tests}
\label{app:pvalues}

\tableref{tab:pvalues} reports the $p$-values summarised by the asterisks in \tableref{tab:diagnosis}.
Each test compares the AUROC of LURIA with that of one model on one task, with ADNI and AIBL pooled as strata.
All 12 comparisons are significant at $p<0.05$, four of them at $p<0.01$; the closest is against AG-JEPA for MCI/AD ($p=0.046$), where LURIA's margin is large on ADNI but small on AIBL.

\begin{table}[htbp]
\floatconts
  {tab:pvalues}%
  {\caption{\textbf{Paired AUROC comparisons.} Two-sided paired DeLong tests \citep{DeLong_1988} of LURIA against each model, computed per cohort and combined with subject-count weights ($^{*}p<0.05$, $^{**}p<0.01$, $^{***}p<0.001$).
  These exploratory tests compare predictions; they do not test the effect of cognitive grounding.}}%
  {\begin{tabular}{lccc}
\toprule
LURIA vs & CN/MCI & CN/AD & MCI/AD \\
\midrule
AI\_diagnosis$^\dagger$ & \PvAIdiagnosisCNvsMCIHolm$^{**}$ & \PvAIdiagnosisCNvsADHolm$^{**}$ & \PvAIdiagnosisMCIvsADHolm$^{*}$ \\
\midrule
NeuroJEPA & \PvNeuroJEPACNvsMCIHolm$^{*}$ & \PvNeuroJEPACNvsADHolm$^{*}$ & \PvNeuroJEPAMCIvsADHolm$^{**}$ \\
NeuroVFM & \PvNeuroVFMCNvsMCIHolm$^{*}$ & $\PvNeuroVFMCNvsADHolm$$^{***}$ & \PvNeuroVFMMCIvsADHolm$^{*}$ \\
AG-JEPA & \PvAGJEPACNvsMCIHolm$^{*}$ & \PvAGJEPACNvsADHolm$^{*}$ & \PvAGJEPAMCIvsADHolm$^{*}$ \\
\bottomrule
\end{tabular}
}
\end{table}

\subsection{Cognition from MRI: full results}
\label{app:cognition}

\tableref{tab:global,tab:domains} complement \tableref{tab:cognition} with the MAE of the global scores and the bootstrap SDs of all MAEs.
For the global scores, the MAE in \tableref{tab:global} agrees with the $R^2$ of \tableref{tab:cognition}: LURIA has the lowest error of the MRI models in both cohorts, and on AIBL the lowest of all five models, 1.857 MMSE and 0.250 CDR points; on ADNI, AI\_diagnosis, given the items of the other tests, has a comparable MMSE error.
For the domain composites in \tableref{tab:domains}, LURIA has the lowest error of the MRI models for memory, orientation, language and visuospatial ability, and Neuro-JEPA for executive function.

\begin{table}[htbp]
\floatconts
  {tab:global}%
  {\caption{\textbf{Global cognitive scores}: MAE (bootstrap SD as subscript) and ridge-probe $R^2$.
  Markers as in \tableref{tab:diagnosis}; $^{\star}$: reference beats the best MRI model.}}%
  {\setlength{\tabcolsep}{1.7pt}
\begin{tabular}{lcccccccc}
\toprule
 & \multicolumn{4}{c}{MMSE} & \multicolumn{4}{c}{CDR global} \\
\cmidrule(lr){2-5}\cmidrule(lr){6-9}
 & \multicolumn{2}{c}{ADNI} & \multicolumn{2}{c}{AIBL} & \multicolumn{2}{c}{ADNI} & \multicolumn{2}{c}{AIBL} \\
\cmidrule(lr){2-3}\cmidrule(lr){4-5}\cmidrule(lr){6-7}\cmidrule(lr){8-9}
Model & MAE$\downarrow$ & $R^2\uparrow$ & MAE$\downarrow$ & $R^2\uparrow$ & MAE$\downarrow$ & $R^2\uparrow$ & MAE$\downarrow$ & $R^2\uparrow$ \\
\midrule
AI\_diagnosis$^\dagger$ & \refwin{\GlobAIdiagnosisADNIMMSEMAE$_{\pm\GlobAIdiagnosisADNIMMSEMAESD}$} & \refwin{\GlobAIdiagnosisADNIMMSERsq} & \GlobAIdiagnosisAIBLMMSEMAE$_{\pm\GlobAIdiagnosisAIBLMMSEMAESD}$ & \GlobAIdiagnosisAIBLMMSERsq & \GlobAIdiagnosisADNICDRglobalMAE$_{\pm\GlobAIdiagnosisADNICDRglobalMAESD}$ & \GlobAIdiagnosisADNICDRglobalRsq & \GlobAIdiagnosisAIBLCDRglobalMAE$_{\pm\GlobAIdiagnosisAIBLCDRglobalMAESD}$ & \GlobAIdiagnosisAIBLCDRglobalRsq \\
\midrule
NeuroJEPA & \tie{\GlobNeuroJEPAADNIMMSEMAE$_{\pm\GlobNeuroJEPAADNIMMSEMAESD}$} & \tie{\GlobNeuroJEPAADNIMMSERsq} & \tie{\GlobNeuroJEPAAIBLMMSEMAE$_{\pm\GlobNeuroJEPAAIBLMMSEMAESD}$} & \tie{\GlobNeuroJEPAAIBLMMSERsq} & \tie{\GlobNeuroJEPAADNICDRglobalMAE$_{\pm\GlobNeuroJEPAADNICDRglobalMAESD}$} & \tie{\GlobNeuroJEPAADNICDRglobalRsq} & \GlobNeuroJEPAAIBLCDRglobalMAE$_{\pm\GlobNeuroJEPAAIBLCDRglobalMAESD}$ & \GlobNeuroJEPAAIBLCDRglobalRsq \\
NeuroVFM & \GlobNeuroVFMADNIMMSEMAE$_{\pm\GlobNeuroVFMADNIMMSEMAESD}$ & \GlobNeuroVFMADNIMMSERsq & \GlobNeuroVFMAIBLMMSEMAE$_{\pm\GlobNeuroVFMAIBLMMSEMAESD}$ & \GlobNeuroVFMAIBLMMSERsq & \GlobNeuroVFMADNICDRglobalMAE$_{\pm\GlobNeuroVFMADNICDRglobalMAESD}$ & \GlobNeuroVFMADNICDRglobalRsq & \tie{\GlobNeuroVFMAIBLCDRglobalMAE$_{\pm\GlobNeuroVFMAIBLCDRglobalMAESD}$} & \GlobNeuroVFMAIBLCDRglobalRsq \\
AG-JEPA & \GlobAGJEPAADNIMMSEMAE$_{\pm\GlobAGJEPAADNIMMSEMAESD}$ & \GlobAGJEPAADNIMMSERsq & \GlobAGJEPAAIBLMMSEMAE$_{\pm\GlobAGJEPAAIBLMMSEMAESD}$ & \GlobAGJEPAAIBLMMSERsq & \GlobAGJEPAADNICDRglobalMAE$_{\pm\GlobAGJEPAADNICDRglobalMAESD}$ & \GlobAGJEPAADNICDRglobalRsq & \GlobAGJEPAAIBLCDRglobalMAE$_{\pm\GlobAGJEPAAIBLCDRglobalMAESD}$ & \tie{\GlobAGJEPAAIBLCDRglobalRsq} \\
\rowcolor{oursrow}LURIA & \best{\GlobLURIAADNIMMSEMAE$_{\pm\GlobLURIAADNIMMSEMAESD}$} & \best{\GlobLURIAADNIMMSERsq} & \best{\GlobLURIAAIBLMMSEMAE$_{\pm\GlobLURIAAIBLMMSEMAESD}$} & \best{\GlobLURIAAIBLMMSERsq} & \best{\GlobLURIAADNICDRglobalMAE$_{\pm\GlobLURIAADNICDRglobalMAESD}$} & \best{\GlobLURIAADNICDRglobalRsq} & \best{\GlobLURIAAIBLCDRglobalMAE$_{\pm\GlobLURIAAIBLCDRglobalMAESD}$} & \best{\GlobLURIAAIBLCDRglobalRsq} \\
\bottomrule
\end{tabular}
}
\end{table}
\begin{table}[htbp]
\floatconts
  {tab:domains}%
  {\caption{\textbf{ADNI domain composites}: MAE with bootstrap SD as subscript (higher composite = better cognition). Markers as in \tableref{tab:global}.}}%
  {\setlength{\tabcolsep}{3pt}
\begin{tabular}{lccccc}
\toprule
Model & Memory & Orientation & Exec./attention & Language & Visuospatial \\
\midrule
AI\_diagnosis$^\dagger$ & \DomAIdiagnosisMemoryMAE$_{\pm\DomAIdiagnosisMemoryMAESD}$ & \DomAIdiagnosisOrientationMAE$_{\pm\DomAIdiagnosisOrientationMAESD}$ & \refwin{\DomAIdiagnosisExecutiveattentionMAE$_{\pm\DomAIdiagnosisExecutiveattentionMAESD}$} & \refwin{\DomAIdiagnosisLanguageMAE$_{\pm\DomAIdiagnosisLanguageMAESD}$} & \DomAIdiagnosisVisuospatialMAE$_{\pm\DomAIdiagnosisVisuospatialMAESD}$ \\
\midrule
NeuroJEPA & \tie{\DomNeuroJEPAMemoryMAE$_{\pm\DomNeuroJEPAMemoryMAESD}$} & \tie{\DomNeuroJEPAOrientationMAE$_{\pm\DomNeuroJEPAOrientationMAESD}$} & \best{\DomNeuroJEPAExecutiveattentionMAE$_{\pm\DomNeuroJEPAExecutiveattentionMAESD}$} & \DomNeuroJEPALanguageMAE$_{\pm\DomNeuroJEPALanguageMAESD}$ & \DomNeuroJEPAVisuospatialMAE$_{\pm\DomNeuroJEPAVisuospatialMAESD}$ \\
NeuroVFM & \DomNeuroVFMMemoryMAE$_{\pm\DomNeuroVFMMemoryMAESD}$ & \DomNeuroVFMOrientationMAE$_{\pm\DomNeuroVFMOrientationMAESD}$ & \DomNeuroVFMExecutiveattentionMAE$_{\pm\DomNeuroVFMExecutiveattentionMAESD}$ & \DomNeuroVFMLanguageMAE$_{\pm\DomNeuroVFMLanguageMAESD}$ & \DomNeuroVFMVisuospatialMAE$_{\pm\DomNeuroVFMVisuospatialMAESD}$ \\
AG-JEPA & \DomAGJEPAMemoryMAE$_{\pm\DomAGJEPAMemoryMAESD}$ & \DomAGJEPAOrientationMAE$_{\pm\DomAGJEPAOrientationMAESD}$ & \DomAGJEPAExecutiveattentionMAE$_{\pm\DomAGJEPAExecutiveattentionMAESD}$ & \tie{\DomAGJEPALanguageMAE$_{\pm\DomAGJEPALanguageMAESD}$} & \tie{\DomAGJEPAVisuospatialMAE$_{\pm\DomAGJEPAVisuospatialMAESD}$} \\
\rowcolor{oursrow}LURIA & \best{\DomLURIAMemoryMAE$_{\pm\DomLURIAMemoryMAESD}$} & \best{\DomLURIAOrientationMAE$_{\pm\DomLURIAOrientationMAESD}$} & \tie{\DomLURIAExecutiveattentionMAE$_{\pm\DomLURIAExecutiveattentionMAESD}$} & \best{\DomLURIALanguageMAE$_{\pm\DomLURIALanguageMAESD}$} & \best{\DomLURIAVisuospatialMAE$_{\pm\DomLURIAVisuospatialMAESD}$} \\
\bottomrule
\end{tabular}
}
\end{table}

\end{document}